\documentclass[10pt,twocolumn,letterpaper]{article}

\usepackage[pagenumbers]{cvpr}      
\usepackage{multirow}

\definecolor{cvprblue}{rgb}{0.21,0.49,0.74}
\usepackage[pagebackref,breaklinks,colorlinks,allcolors=cvprblue]{hyperref}

\usepackage{zebra-goodies}
\usepackage{skeldoc}
\usepackage{graphicx}
\usepackage{booktabs}
\usepackage{adjustbox}
\usepackage{float}

\def\confName{CVPR}
\def\confYear{2027}

\usepackage{multirow}
\usepackage{xcolor}
\usepackage{colortbl}

\definecolor{cirblue}{RGB}{235,243,252}
\definecolor{refgray}{gray}{0.45}

\newcommand{\codbest}[1]{\textbf{#1}}
\newcommand{\codsecond}[1]{\underline{#1}}
\newcommand{\codref}[1]{\textcolor{refgray}{(#1)}}
\newcommand{\codrefname}[1]{\textcolor{refgray}{#1}}

\def\confName{CVPR}
\def\confYear{2027}

\title{Compositional Inverse Rendering: Objects as Imperfect Light Probes}

\author{
    Paul-Emile Barranger$^{1}$ \qquad
    Ryo Kawahara$^{2}$ \qquad
    Ko Nishino$^{2}$\\[3pt]
    $^{1}$CentraleSupélec, Université Paris-Saclay\\
    $^{2}$Kyoto University\\[3pt]
    {\small\url{https://vision.ist.i.kyoto-u.ac.jp/}}
}

\DeclareMathOperator{\RefNet}{RefNet}
\DeclareMathOperator{\IllNet}{IllNet}
\DeclareMathOperator{\LightPropNet}{LightPropNet}

\begin{document}
\raggedbottom

\twocolumn[{
\maketitle
\begin{center}
    \vspace{-5mm}

    \includegraphics[width=\textwidth]{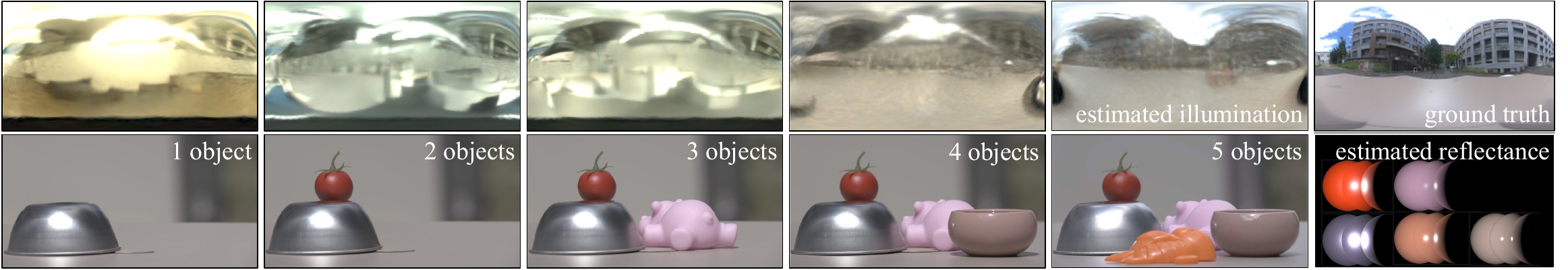}

    \vspace{-3mm}

    \captionsetup{type=figure}
    \captionof{figure}{
Every object is a lossy light probe. A real scene (bottom) gains one object at a time, and the illumination recovered by Compositional Inverse Rendering (top) approaches the ground truth (top right) as their evidence is composed. Each object contributes different frequencies and different regions of the environment. Bottom right: the jointly recovered reflectance of each object.
    }
    \label{fig:opening}
\end{center}
}]
\maketitle
\begin{abstract}

Every object in a scene serves as a light probe, albeit a lossy one. Its reflectance dictates which frequencies of the illumination are transmitted, and its shape decides which part of the environment is reflected into the camera. No two objects lose the surroundings identically. Recovering illumination and reflectance thus requires composing evidence across objects, which existing methods do implicitly for only a predetermined number of objects. We introduce Compositional Inverse Rendering (CIR), which makes this composition explicit and physically based, freeing it from any fixed object count. Each object follows its own stochastic diffusion trajectory in reflectance-map space and proposes a scene illumination. We compose these proposals across every frequency and direction by a parameter-free inverse-variance fusion derived from the first principles of radiometric image formation. The fused consensus then conditions the next inverse rendering step of each object. We also introduce the Compositional Objects Dataset (COD), 16 real scenes captured in nested configurations of one to five objects under fixed illumination. On synthetic scenes and on COD, CIR recovers illumination and reflectance more accurately than independent inference and than the best single object, and improves as objects are added, including at object counts never seen in training.

\end{abstract}    
\section{Introduction}
\label{sec:intro}

No object other than a mirror ball directly reveals the entire surrounding environment in its reflection. Every other object modulates it and betrays only a part of it. A glazed mug squashes a window into a bright streak, a terracotta pot blurs the same window into a broad gradient, and a polished tabletop shows only the sliver of the room it points at. Every object in a scene is a light probe, and every one is lossy. Its material decides which frequencies of the illumination survive reflection, and its shape which parts of the environment it reflects toward the camera.

Inverting this radiometric process to recover light and materials from object appearances poses two fundamental problems. The first is ambiguity. A green surface may be a green material under white light or a white one under green light, and, more critically, a blurred appearance may be a rough material under sharp light or a smooth one under diffuse light~\cite{ramamoorthi2001signal}. Because reflection attenuates the high frequencies of the illumination, many environments remain consistent with an observed appearance~\cite{enyo2024drm}. The second is composition. Each object reflects a different part of the illumination at a different level of detail, so evidence must be composed across objects whose number and informativeness vary by scene.

Generative inverse rendering addresses ambiguity directly, sampling the physical explanations consistent with an observation instead of averaging them. DRM~\cite{enyo2024drm} does this for a single object of known shape, with a diffusion process in reflectance-map space that polishes the observed material step by step toward a mirror, whose reflectance map is the illumination itself. The recovered illumination is, however, limited to what that one object transmits. Under One Sun~\cite{yoshii2026underonesun} lifts this to several objects, evolving their trajectories in one network with cross-object attention to arrive at better disentanglement. But the composition stays implicit in learned features; one cannot tell which object supports a recovered light source; and, most importantly, the network is tied to the number of objects it was trained with. Using all the objects a real scene presents means knowing what each one's evidence is worth, and accepting as many as the scene contains.

We propose Compositional Inverse Rendering (CIR), which composes the evidence of individual objects explicitly. We assume the shape of each object is known and its reflectance is homogeneous, both of which existing shape reconstruction and segmentation methods can provide. Each object follows its own radiometric diffusion trajectory and proposes an illumination. We compose the proposals according to how much each object can be trusted at every frequency and every direction of the surrounding illumination. Radiometric image formation determines both. An object's reflectance filters the illumination~\cite{ramamoorthi2001signal}, so its material dictates which frequencies survive in its appearance, while the reflected directions of its visible normals determine which parts of the environment are observed. From these two quantities we derive a canonical composition rule, an inverse-variance fusion with no tuned parameters. The explicit composition also lets us resolve the ambiguity of overall intensity and color between objects. Because the rule is derived rather than learned, and each object carries its own reliability, evidence from any number of objects composes under the same rule, and every part of the result can be traced to the objects that supplied it.

We then close the composition into a loop. At every reverse step, the consensus returns to every object, which reinterprets its own appearance against what all the objects support. The shared networks see one object and one consensus at a time, so nothing in the architecture depends on the number of objects either. The trajectories are stochastic, and each run yields a reflectance for every object and a single environment map, one plausible explanation among many. Objects are inferred separately, build up a single illumination together, and are in turn sharpened by it. We leave learning to the inversion, the ill-posed part of the problem, and let physics dictate the composition.

Existing datasets for object-centric inverse rendering either capture each object alone~\cite{yamashita2023nlmvs} or fix the number of objects at three~\cite{yoshii2026underonesun}, so neither shows how an estimate changes as objects are added. We therefore introduce the Compositional Objects Dataset (COD), 79 HDR images of 16 real indoor and outdoor scenes, each captured in nested configurations of one to five everyday objects under fixed illumination and viewpoint (Sec.~\ref{sec:COD}), with image-aligned normals for every object and a camera-aligned HDR environment map for every scene. The nesting isolates what each added object contributes, and objects recurring across scenes test whether a recovered reflectance stays fixed when only the light changes. We will release COD and all code.

We evaluate CIR on synthetic scenes, nLMVS~\cite{yamashita2023nlmvs}, and COD. Trained with two objects, CIR runs on up to five without retraining. It recovers illumination more accurately than independent single-object inference, than the best single object chosen by an oracle, and than MultiGP~\cite{yoshii2026underonesun}, with a log-RMSE of 1.16 against 1.21 and 1.25 on synthetic scenes, so it composes evidence rather than selecting it. Its reflectance is also far more accurate than MultiGP. On COD, accuracy improves with every added object, from a log-RMSE of 1.40 with one object to 0.98 with five. The composition weights show which object supplies each frequency band and direction of the recovered illumination. These results show that compositional inverse rendering lets us make full use of the appearance of every object in a scene.

\section{Related Work}
\label{sec:related_work}

\begin{figure*}[t]
    \centering
    \includegraphics[width=\textwidth]{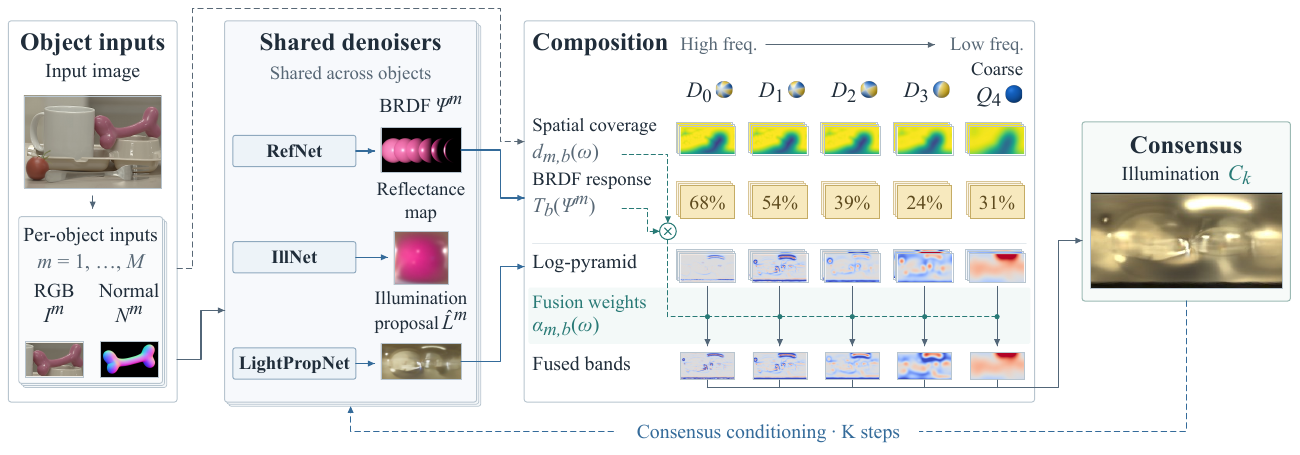}
    \vspace{-2.0em}
    \caption{
Overview of CIR. Each of the $M$ objects passes through the same networks. RefNet estimates its reflectance, IllNet moves its reflectance map one stochastic step toward a mirror, and LightPropNet turns it into an illumination proposal. The composition splits each proposal into a log pyramid and fuses every level and direction with weights derived from image formation, the product of the object's spatial coverage and its frequency response. The consensus conditions every object's next step. The networks see one object and the consensus at a time and the composition is not learned, so CIR handles any number of objects.
}
    \label{fig:overview}
\end{figure*}
\paragraph{Single-object inverse rendering.}
The appearance of an object is formed by three radiometric constituents: its shape, its reflectance, and the illumination incident on it. Shape has become the most accessible of the three, as learned geometric priors now recover surface normals and depth from a single image well enough to be taken as input~\cite{dsine,stablenormal,moge}. Separating the remaining two is essential for relighting the object, replacing its material, or interpreting its surroundings, and remains fundamentally challenging even when the shape is known. Early methods invert image formation directly to estimate the two together~\cite{lombardi2012reflectance}, and others treat a known object in the scene as a light probe~\cite{weber2018learning,wei2020object,yu2023alp}. Learning-based methods predict intermediate representations such as reflectance maps~\cite{rematas2016deep,georgoulis2016delight}, or rely on neural BRDF models~\cite{chen2021invertible} and differentiable rendering~\cite{chen2021dibrpp}. These methods recover physically meaningful radiometric constituents, but each returns a single estimate. Because reflection attenuates the angular detail of the illumination~\cite{ramamoorthi2001signal}, many combinations of material and illumination explain the same appearance equally well, and a single estimate cannot represent this ambiguity.

\vspace{-8pt}
\paragraph{Generative perception.}
A recent line of work addresses this ambiguity directly. Rather than returning a point estimate, these methods explicitly model and sample the distribution of plausible explanations of an appearance. This framing, generative perception~\cite{han2025generative}, has been applied to shape and material from a single image~\cite{han2024multistable} and from small motion~\cite{han2025generative}. For illumination, DPI~\cite{lyu2023dpi} draws lighting from a learned environment-map prior inside differentiable rendering, DiffusionLight~\cite{phongthawee2024diffusionlight,phongthawee2026turbo} paints a virtual chrome ball into the image and unwraps it, and IllumiDiff and LuxDiT~\cite{shen2025illumidiff,liang2025luxdit} generate environment maps with image and video diffusion models. Other methods apply diffusion priors to intrinsic and material decomposition~\cite{kocsis2024iid,zeng2024rgbx}.

DRM~\cite{enyo2024drm}, which predates the term, realizes ambiguity-aware inverse rendering for a single object by deriving a generative process that is itself radiometric. Its diffusion trajectory carries an observed reflectance map step by step toward that of a canonical mirror, whose appearance is the illumination, so its samples are joint explanations of material and light. What any such trajectory can recover, however, is bounded by its one object. A rough surface transmits only the coarse structure of the environment, and any surface reflects only the part its shape turns toward the camera. The ambiguity it samples is therefore the one a single object's appearance leaves.

\vspace{-8pt}
\paragraph{Reducing the ambiguity.}
The ambiguity narrows when there is more than one appearance to explain. Each additional observation varies one factor of image formation and so exposes a part of the light that a single appearance leaves undetermined. Multiple viewpoints vary the direction from which a surface is seen~\cite{yamashita2024deepsharm,wu2026mvinverse,lin2025iris}, and multiple lighting conditions vary the environment itself~\cite{he2025neurallightrig,li2025idarb}. Object motion in front of a static camera varies the pose, so that the same surface meets the environment from new orientations over a video~\cite{yunus2026dynamic}. Accidental cues within one image, such as cast shadows~\cite{verbin2024eclipse}, can serve as well. Several objects in one image are arguably the most natural such variation. The camera and the illumination stay fixed, and only material and shape change from one object to the next within a single capture. Under One Sun~\cite{yoshii2026underonesun} brings this into generative perception, evolving the radiometric trajectories of several objects inside one network that exchanges information through cross-object attention.

CIR takes the same premise but derives, rather than learns, how evidence across objects is composed. Image formation determines what each object reveals of the illumination, since its reflectance fixes the frequencies that survive and its visible normals the directions it observes~\cite{ramamoorthi2001signal,mahajan2006frequency}. We therefore keep per-object inference separate from composition and derive the composition rule from these two quantities. Confidence-weighted fusion of per-view decompositions has been proposed with weights learned from data~\cite{kocsis2026fusion}, whereas ours follow from image formation and carry no free parameters. Because each object's contribution depends on that object alone, the same rule applies to any number of objects, and every part of the recovered illumination traces back to the objects that supplied it.

\section{Compositional Inverse Rendering}
\label{sec:method}

Recovering reflectance and illumination from several objects requires solving two tasks: inverting each object's appearance on its own and composing evidence across objects. CIR learns only the first. A composition learned from data holds for the numbers of objects it was trained on, whereas one derived from image formation holds for any number, so CIR can use the evidence of every object in a scene.

\subsection{Overview}
\label{sec:overview}

As depicted in \cref{fig:overview}, CIR recovers the reflectance of every object in an image and the illumination they share. We observe $M$ objects under a shared, distant, unknown illumination $L$. Object $m$ has a known camera-relative normal map $N^m$ and an unknown homogeneous reflectance $\Psi^m$, parameterized by the Disney BRDF model~\cite{burley2012physically}. Following DRM~\cite{enyo2024drm}, we represent its appearance as a reflectance map $L_r^{(m,K)}$, indexed by surface normal and completed by ObsNet~\cite{enyo2024drm} where its angular support is sparse, which factors out its shape and leaves reflectance and illumination as the only unknowns. We seek the joint posterior
\begin{equation}
p\left(L,\Psi^{1:M} \mid L_r^{(1:M,K)},N^{1:M}\right)
\label{eq:target_posterior}
\end{equation}
by repeating reverse steps until each object's reflectance reaches the mirror. In each step $k$, every object updates its reflectance map $L_r^{(m,k)}$ and proposes an illumination $\widehat L^{(m,k)}$ for the scene, indexed by incident direction $\omega$. The proposals disagree, because a rough object cannot report fine angular detail and a flat one cannot report directions it never reflects toward the camera. CIR composes them into a consensus $C_k$, weighting each by its reliability at every frequency and direction, and returns $C_k$ to every object as the reflectance map of a mirror, so that RefNet and IllNet read one object and the consensus in the same domain, the consensus standing in for all other objects. LightPropNet reads the object alone. Changing $M$ therefore changes only the number of proposals entering the composition.

\subsection{Per-object inverse rendering}
\label{sec:peragent}

A standard diffusion model generates samples of a data distribution by progressively denoising Gaussian noise. DRM~\cite{enyo2024drm} instead samples the illumination from an observed reflectance map, by representing it as the reflectance map of a mirror, which reflects one incident direction into each surface normal and so reproduces the illumination itself. The forward process roughens this mirror step by step until it matches the observed object, progressively blurring the reflectance map, so each step $k$ corresponds to a reflectance $\Psi^{(m,k)}$ on a path from the mirror $\Psi_0$ at $k=0$ to the observed reflectance at $k=K$. Gaussian noise added at every step makes this otherwise deterministic process stochastic. The reverse process polishes the surface step by step, $L_r^{(m,K)}\rightarrow\cdots\rightarrow L_r^{(m,0)}$, until $k=0$ recovers the illumination. Many reflectance and illumination pairs explain the same observation, and each run samples one.

CIR keeps this process per object and conditions the RefNet and IllNet of DRM on the consensus, so that each object's reflectance estimate and trajectory can use what the other objects have established. RefNet predicts the object's reflectance from its current and observed reflectance maps and the previous consensus,
\begin{equation}
\widehat{\Psi}^{(m,K)}
= \RefNet_{\theta_r}\!\left(L_r^{(m,k)},L_r^{(m,K)},C_{k+1},k\right),
\label{eq:refnet}
\end{equation}
and this one prediction fixes the whole path to the mirror, which we read at step $k$ as $\widehat\Psi^{(m,k)}$. IllNet predicts how the reflectance map changes from one step to the next,
\begin{equation}
\epsilon_{\theta_i}^{m,k}
= \IllNet_{\theta_i}\!\left(L_r^{(m,k)},L_r^{(m,K)},C_{k+1},
\widehat{\Psi}^{(m,k)}\right),
\label{eq:illnet}
\end{equation}
so that $\widehat{\mu}_k^m = L_r^{(m,k)}+\epsilon_{\theta_i}^{m,k}$ and $L_r^{(m,k-1)}\sim\mathcal N(\widehat{\mu}_k^m,\delta^2\mathbf I)$. Unlike in a standard diffusion model, the increment is not a noise estimate but the change in appearance that polishing the surface by one step produces, and the Gaussian term carries the ambiguity the observation leaves. Through the consensus, the object receives evidence in the directions its normals never reflect toward the camera and at the frequencies its reflectance attenuates.

We introduce LightPropNet, which converts the current reflectance map into a mirror and maps it from surface normals to incident directions to obtain the proposal,
\begin{equation}
\widehat{L}^{(m,k)}
= \LightPropNet_{\theta_e}\!\left(L_r^{(m,k)},
\widehat{\Psi}^{(m,k)}\right).
\label{eq:lightprop}
\end{equation}
Running the remaining $k$ reverse steps deterministically, as in DDIM~\cite{song2021ddim}, would also give a proposal, but at $k$ network evaluations per object and step, $\mathcal{O}(K^2)$ over a trajectory, where LightPropNet needs one. Early in the trajectory, LightPropNet fills in from its learned prior the detail the blurred reflectance map lacks, and near $k=0$ it needs little beyond the change of domain. At $k=0$ it needs nothing, so the final consensus composes each object's last reflectance map $L_r^{(m,0)}$, mapped directly to incident directions, instead of the proposals.

We train with $M_{\mathrm{train}}=2$, increasingly conditioning on consensuses generated by the model itself, and finally, following correction training~\cite{ahn2026correction}, train corrective copies of the frozen networks on reflectance maps the model reaches at inference, to correct the errors accumulated along its trajectories (details in the supplementary material).

\subsection{What each object reveals}
\label{sec:reliability}

For a BRDF kernel that is radially symmetric about the reflected view direction, reflection in the reflection parameterization is a convolution on the sphere~\cite{ramamoorthi2001signal}. Expanding the illumination $L$ and the reflectance map $L_r$ in spherical harmonics $Y_{\ell q}$ of degree $\ell\ge0$ and order $|q|\le\ell$, the convolution theorem gives
\begin{equation}
L_r(\ell,q)=k_\Psi(\ell)\,L(\ell,q),
\label{eq:convolution}
\end{equation}
where $k_\Psi(\ell)$, which depends only on the degree, is the $\ell$-th zonal coefficient of the kernel of $\Psi$, scaled by $\sqrt{4\pi/(2\ell+1)}$. The Disney BRDF is only approximately symmetric, so we estimate $|k_\Psi(\ell)|^2$ numerically over a grid of roughness, metallicness, and specular strength.

A mirror has $k_\Psi(\ell)=1$ at every degree. A Lambertian surface has a clamped-cosine kernel whose coefficients are zero for odd $\ell>1$, and degrees $\ell\le2$ hold more than 99\% of its energy~\cite{ramamoorthi2001efficient,basri2003lambertian}. For a glossy surface, roughness determines how fast $k_\Psi(\ell)$ decreases with $\ell$, and metallicness and specular strength determine its overall magnitude, so roughness alone does not determine $k_\Psi$.

Recovering the illumination requires inverting \cref{eq:convolution}, $L(\ell,q)=L_r(\ell,q)/k_\Psi(\ell)$. If each coefficient of object $m$'s reflectance map has error of variance $\sigma_n^2$, the recovered coefficient has variance $\sigma_n^2/|k_\Psi(\ell)|^2$. The error grows as $k_\Psi(\ell)$ decreases, and where $k_\Psi(\ell)=0$, as at every odd $\ell>1$ for a Lambertian surface, the reflectance map does not depend on $L(\ell,q)$ at all. The network then estimates such a coefficient from its learned prior alone.

The shape of the object determines which directions of the illumination appear in its reflectance map. Under an orthographic camera with view direction $\omega_o$, a visible normal $\mathbf n$ reflects $\omega_o$ to
\begin{equation}
r(\mathbf n)=2(\omega_o^\top\mathbf n)\mathbf n-\omega_o ,
\label{eq:reflection_direction}
\end{equation}
and the BRDF places a lobe around $r(\mathbf n)$, the kernel of ~\cref{eq:convolution} expressed as a function of angle. We approximate its profile $\kappa_\Psi(\alpha)$, where $\alpha$ is the angle from the lobe center, by a Gaussian whose width we fit to the tabulated $k_\Psi$. We define the coverage of direction $\omega$ by object $m$ as the largest lobe value that any visible normal $\mathbf n\in\mathcal V_m$ places on it,
\begin{equation}
d_m(\omega)=\max_{\mathbf n\in\mathcal V_m}
\kappa_{\widehat\Psi^{(m,K)}}\!\left(\angle\left(\omega,r(\mathbf n)\right)\right).
\label{eq:density}
\end{equation}
Neighboring normals reflect nearly the same directions and their measurements are strongly correlated, so summing their lobes would raise the confidence without adding information. With the maximum, $d_m$ lies in $[0,1]$ and does not grow with the number of normals reflecting toward $\omega$. We model the variance of the object's estimate at $\omega$ as inversely proportional to $d_m(\omega)$, and evaluate \cref{eq:density} over every visible pixel, since a sparse sample of normals leaves gaps narrower than the lobe of a smooth object.

Combining the two factors, object $m$'s estimate of $L$ at degree $\ell$ and direction $\omega$ has variance $\sigma_n^2/\left(|k_{\widehat\Psi^{(m,K)}}(\ell)|^2 d_m(\omega)\right)$ and precision
\begin{equation}
\pi^{m}(\ell,\omega)
=\frac{|k_{\widehat\Psi^{(m,K)}}(\ell)|^2\,d_m(\omega)}{\sigma_n^2} .
\label{eq:precision}
\end{equation}

\begin{figure}[t]
    \centering
    \includegraphics[width=\columnwidth]{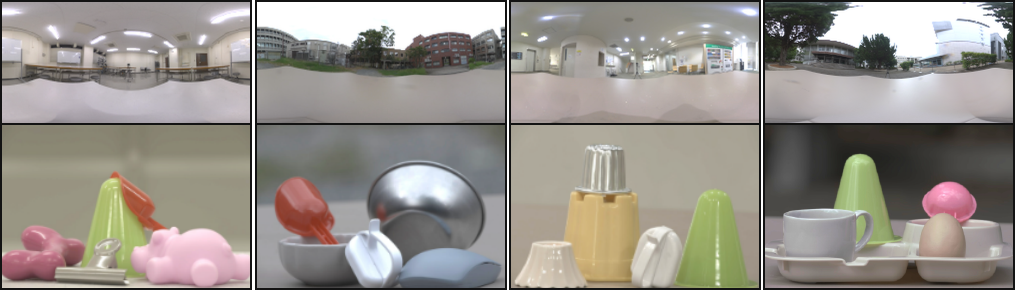}
    \vspace{-1.8em}
    \caption{Example scenes from COD, two indoor and two outdoor, each in its largest configuration (bottom) with the HDR environment map measured in place of the objects (top). The objects span plastic, metal, ceramic, rubber, and coated surfaces, and each scene is captured with nested subsets under the same illumination.
}
    \label{fig:dataset_examples}
\end{figure}

\subsection{Composition}
\label{sec:composition}

\begin{figure*}[t]
\centering

\begingroup

\def\figgap{\hspace{0.001830986\textwidth}}
\def\figheader#1{%
    \makebox[0.122515091\textwidth][c]{\scriptsize #1}%
}

\noindent
\hbox to \textwidth{%
    \hspace*{0.001408451\textwidth}%
    \makebox[0.126760563\textwidth][c]{\scriptsize Inputs}%
    \figgap
    \figheader{IID~\cite{kocsis2024iid}}%
    \figgap
    \figheader{DiffusionLight~\cite{phongthawee2024diffusionlight}}%
    \figgap
    \figheader{DPI~\cite{lyu2023dpi}}%
    \figgap
    \figheader{DRM~\cite{enyo2024drm}}%
    \figgap
    \figheader{MultiGP~\cite{yoshii2026underonesun}}%
    \figgap
    \figheader{\textbf{CIR}}%
    \figgap
    \figheader{GT}%
    \hfil
}

\par\vspace{2pt}

\includegraphics[width=\textwidth]{
    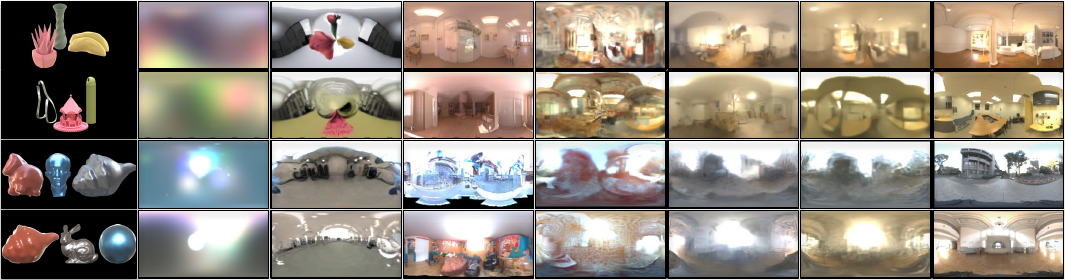
}

\endgroup

\vspace{-0.75em}

\caption{Recovered illumination on Under One Sun (top two rows) and nLMVS (bottom two rows), each at the global scale closest to the ground truth. For DRM we show the oracle selection. CIR recovers both the light sources and the layout of the environment, which single objects and single-image estimators recover only in part.}

\label{fig:qualitative_synth}

\end{figure*}

The precision depends on both degree and direction, which neither the pixels of the environment map nor its harmonic coefficients can weight separately. We therefore decompose each proposal into a Laplacian-style pyramid~\cite{burt1983laplacian} on the sphere, computed in the log domain, whose levels are localized in both. Let $G_{m,b}$ be proposal $m$ blurred by a Gaussian of width $\sigma_b$ on the sphere, with $0=\sigma_0<\cdots<\sigma_4$. Since illumination is positive and its errors are relative rather than additive, the detail levels are differences of logarithms,
\begin{equation}
D_{m,b}(\omega)=\log G_{m,b}(\omega)-\log G_{m,b+1}(\omega),
\label{eq:details}
\end{equation}
for $b=0,\ldots,3$, and the coarsest level $Q_m=G_{m,4}$ completes an exact reconstruction of the proposal.

Each level responds to a range of degrees, which we measure numerically as $S_b(\ell)$. We weight a level by the squared BRDF response averaged over these degrees, with each degree counted by its $2\ell+1$ harmonics,
\begin{equation}
T_b(\Psi)=\frac{\sum_\ell(2\ell+1)\,S_b(\ell)\,|k_\Psi(\ell)|^2}{\sum_\ell(2\ell+1)\,S_b(\ell)} ,
\label{eq:band_transfer}
\end{equation}
which is close to $1$ when the reflectance passes the degrees of level $b$ nearly unattenuated, as a mirror does, and close to $0$ when it suppresses them.

The value of level $b$ at direction $\omega$ depends on the illumination within about $\sigma_b$ of $\omega$, so an object that observes only part of that neighborhood still constrains it. We therefore smooth the coverage with the same Gaussian, $d_{m,b}=\mathcal G_{\sigma_b}\ast d_m$, which is the blending rule of Burt and Adelson~\cite{burt1983multiresolution}, and motivated by the precision model. The composition weights are the normalized precisions
\begin{equation}
\alpha_{m,b}(\omega)
=\frac{T_b(\widehat\Psi^{(m,K)})\,d_{m,b}(\omega)}{\sum_{j=1}^{M}T_b(\widehat\Psi^{(j,K)})\,d_{j,b}(\omega)} .
\label{eq:normalized}
\end{equation}
The noise variance $\sigma_n^2$ is common to all objects and cancels, so the weights contain no tuned quantity and depend only on $\widehat\Psi^{(m,K)}$ and $N^m$, with the former updated at every step while the latter remains fixed. We compose the detail levels in the log domain and the coarse level in radiance,
\begin{equation}
\overline D_b=\sum_{m}\alpha_{m,b}D_{m,b},
\qquad
\overline Q=\sum_{m}\alpha_{m,4}Q_m,
\end{equation}
and reconstruct the consensus as
\begin{equation}
C_k(\omega)=\overline Q(\omega)
\exp\!\left(\sum_{b=0}^{3}\overline D_b(\omega)\right).
\label{eq:consensus}
\end{equation}
With independent, unbiased log-domain errors of variance inversely proportional to the precision, each $\overline D_b$ is the minimum-variance linear unbiased estimate of its level. The weights $\alpha_{m,b}(\omega)$ also record which object supplies the evidence at each level and direction, and we visualize them as attribution maps in \cref{sec:experiments}.

Because a base color can absorb a per-channel gain on the illumination, the proposals differ in overall intensity and color, which would appear as seams in the coarse level. Before the decomposition, we therefore match the mean radiance of the proposals per channel, which a reflectance lobe preserves, and undo the match when the consensus returns to each object (more details in the supplementary material).

\begin{figure*}[t]
\centering

\begingroup

\def\codgap{\hspace{0.00183\textwidth}}
\def\codheader#1{%
    \makebox[0.12700\textwidth][c]{\scriptsize #1}%
}

\noindent
\hbox to \textwidth{%
    \hspace*{0.00141\textwidth}%
    \makebox[0.09538\textwidth][c]{\scriptsize Inputs}%
    \codgap
    \codheader{IID~\cite{kocsis2024iid}}%
    \codgap
    \codheader{DiffusionLight~\cite{phongthawee2024diffusionlight}}%
    \codgap
    \codheader{DPI~\cite{lyu2023dpi}}%
    \codgap
    \codheader{DRM~\cite{enyo2024drm}}%
    \codgap
    \codheader{MultiGP~\cite{yoshii2026underonesun}}%
    \codgap
    \codheader{\textbf{CIR}}%
    \codgap
    \codheader{GT}%
    \hfil
}

\par\vspace{2pt}

\includegraphics[
    width=\textwidth
]{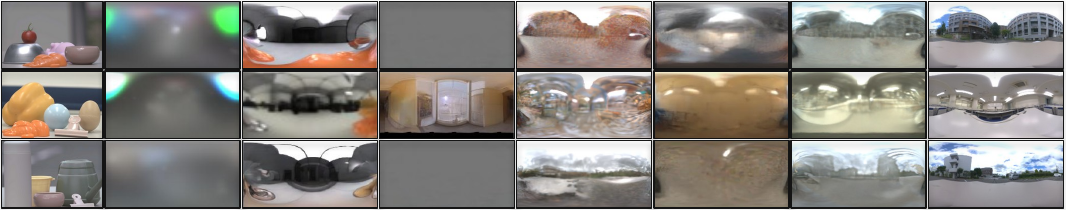}

\endgroup

\vspace{-0.75em}

\caption{Recovered illumination on COD for two outdoor scenes and one indoor scene, each at the global scale closest to the ground truth. For DRM we show the oracle selection. CIR recovers the layout of the light sources, whereas single-image estimators, without the reflectance of the objects, recover at most the overall color of the illumination or a plausible environment that does not match the scene. }

\label{fig:qualitative_cod}

\end{figure*}

\section{Compositional Objects Dataset}
\label{sec:COD}
COD contains 16 real scenes, 8 indoor and 8 outdoor, each captured in nested configurations of one to five everyday objects under fixed illumination and viewpoint (\cref{fig:dataset_examples}). Its 79 HDR images hold 241 object observations, and several objects recur across scenes, so their recovered reflectance can be compared across illuminations. Each HDR image merges nine RAW exposures from a Sony $\alpha$7S III. For each scene, we replaced the objects with a RICOH THETA Z1 to capture an HDR environment map, aligned to the camera through the reflection of a metal sphere, so the map excludes light the objects reflect onto one another. Normal maps and masks come from Artec Eva scans posed with MegaPose~\cite{labbe2022megapose}. We will release COD.

\section{Experiments}
\label{sec:experiments}
We test three claims: CIR composes evidence across objects rather than selecting the most informative one (\cref{sec:benchmark}); its estimate improves as objects are added, including at object counts never seen in training (\cref{sec:accumulation}); and the derived weights and the feedback loop each contribute to this (\cref{sec:ablation}). We then show what the weights reveal about each object (\cref{sec:attribution}) and evaluate the distribution of the recovered illumination (\cref{sec:ambiguity}).

\vspace{-8pt}
\paragraph{Datasets.}
The synthetic dataset of Under One Sun~\cite{yoshii2026underonesun} provides ground truth reflectance for every object. Since CIR assumes homogeneous reflectance, we replace its spatially varying base colors with uniform ones and keep all other parameters. nLMVS~\cite{yamashita2023nlmvs} provides real objects under six captured environments, from which we draw 27 configurations of $M=3$ and $M=5$ objects. COD (\cref{sec:COD}) provides real scenes with one to five objects. All networks of CIR are trained with $M_{\mathrm{train}}=2$, so every evaluation with $M\ge3$ uses object counts never seen in training.

\vspace{-8pt}
\paragraph{Baselines.}
We run DRM~\cite{enyo2024drm} on each object independently and combine the estimates in three ways. Mirror-closest keeps the estimate whose recovered reflectance is closest to a mirror. Oracle keeps the estimate closest to the ground truth, the best possible selection. Late fusion applies our composition once to the final estimates. We also compare with MultiGP~\cite{yoshii2026underonesun}, fixed at $M=3$, and with the illumination estimators IID~\cite{kocsis2024iid}, DiffusionLight~\cite{phongthawee2024diffusionlight}, and DPI~\cite{lyu2023dpi}, which take the full image as input.

\begin{table*}[t]
\centering
\caption{Illumination and reflectance accuracy on Under One Sun and nLMVS, averaged over five seeds. CIR is best or tied on every illumination metric, including against the oracle, which selects the best single object with ground truth. Its reflectance is close to that of DRM, whose three combinations share per-object estimates, and far more accurate than MultiGP's ($M=3$ only).}
\label{tab:main_results}

\vspace{-0.5pt}

\scriptsize
\setlength{\tabcolsep}{3pt}
\renewcommand{\arraystretch}{0.95}

\begin{adjustbox}{max width=\textwidth,center}
\begin{tabular}{@{}lccccc@{\hspace{12pt}}cccccccc@{}}

&
\multicolumn{5}{c}{Under One Sun ($M=3$)}
&
\multicolumn{8}{c}{nLMVS} \\

\cmidrule(lr){2-6}
\cmidrule(l){7-14}

&
\multicolumn{5}{c}{}
&
\multicolumn{4}{c}{$M=3$}
&
\multicolumn{4}{c}{$M=5$} \\

\cmidrule(lr){7-10}
\cmidrule(l){11-14}

Method
& log-RMSE$\downarrow$
& PSNR$\uparrow$
& SSIM$\uparrow$
& LPIPS$\downarrow$
& BRDF$\downarrow$

& log-RMSE$\downarrow$
& PSNR$\uparrow$
& SSIM$\uparrow$
& LPIPS$\downarrow$

& log-RMSE$\downarrow$
& PSNR$\uparrow$
& SSIM$\uparrow$
& LPIPS$\downarrow$ \\

\midrule

IID~\cite{kocsis2024iid}
& 1.46 & 11.8 & 0.45 & 0.70 & --
& 1.15 & 12.3 & 0.37 & 0.74
& 1.08 & 13.0 & 0.37 & 0.72 \\

DiffusionLight~\cite{phongthawee2024diffusionlight}
& 1.63 & 11.1 & 0.36 & 0.66 & --
& 1.24 & 13.0 & 0.31 & 0.63
& 1.12 & 13.4 & 0.32 & 0.63 \\

DPI~\cite{lyu2023dpi}
& 1.72 & 11.5 & 0.37 & 0.59 & --
& 3.24 & 10.3 & 0.27 & 0.67
& 3.44 & 10.2 & 0.29 & 0.67 \\

DRM~\cite{enyo2024drm} mirror-closest
& 1.35 & 13.3 & 0.35 & 0.59 & \textbf{0.79}
& 1.24 & 13.4 & 0.28 & 0.60
& 1.26 & 13.5 & 0.28 & 0.60 \\

DRM~\cite{enyo2024drm} oracle
& 1.21 & 14.1 & 0.37 & 0.58 & --
& 1.00 & 14.3 & 0.31 & 0.60
& 0.96 & 14.5 & 0.32 & 0.60 \\

DRM~\cite{enyo2024drm} late fusion
& 1.23 & 14.2 & 0.37 & 0.58 & --
& 0.97 & 14.6 & 0.33 & \textbf{0.58}
& 0.95 & 14.7 & 0.35 & \textbf{0.58} \\

MultiGP~\cite{yoshii2026underonesun}
& 1.25 & 13.6 & 0.43 & 0.56 & 1.24
& 1.01 & 14.3 & \textbf{0.37} & 0.61
& -- & -- & -- & -- \\

\midrule

CIR (ours)
& \textbf{1.16}
& \textbf{14.8}
& \textbf{0.47}
& \textbf{0.54}
& 0.83

& \textbf{0.96}
& \textbf{14.7}
& \textbf{0.37}
& \textbf{0.58}

& \textbf{0.92}
& \textbf{14.9}
& \textbf{0.38}
& \textbf{0.58} \\

\end{tabular}
\end{adjustbox}

\end{table*}

\vspace{-8pt}
\paragraph{Metrics.}
We evaluate environment maps with log-RMSE on HDR radiance and with PSNR, SSIM, and LPIPS after tone mapping, and reflectance with the log-RMSE of the BRDF evaluated on the MERL angular grid. All metrics are computed after fitting a single global scale per estimate and averaged over five seeds. Per-pixel metrics on an environment map reward blurred estimates when the illumination is uncertain~\cite{blau2018perception}, so we also evaluate the appearance the estimates produce. We relight spheres of seven materials, from diffuse through rough conductors to a mirror, from six viewpoints, and re-render the input objects with their recovered reflectance and illumination.

\subsection{Composition against selection}
\label{sec:benchmark}
If several objects helped only because one is informative, selecting it would suffice, and the oracle makes this alternative as strong as possible. CIR outperforms the oracle on every metric and benchmark in \cref{tab:main_results}, so it draws on more than one object at a time. It is also best or tied against late fusion, which shares its composition but not its feedback, and MultiGP, which learns the composition for a fixed number of objects. Its reflectance is far more accurate than MultiGP's and close to independent DRM's. \Cref{fig:qualitative_synth,fig:qualitative_cod} show that CIR recovers sharp boundaries and localized light sources that other methods miss or blur (more in the supplementary material). Of the single-image estimators, IID recovers mainly low-frequency illumination, DiffusionLight tends to reproduce the visible scene rather than the environment, and DPI often misses the lighting structure, returning nearly uniform gray on some COD scenes even with the matching indoor or outdoor checkpoint.

\subsection{Evidence accumulation}
\label{sec:accumulation}

\begin{figure}[t]
    \centering
    \includegraphics[width=\columnwidth]{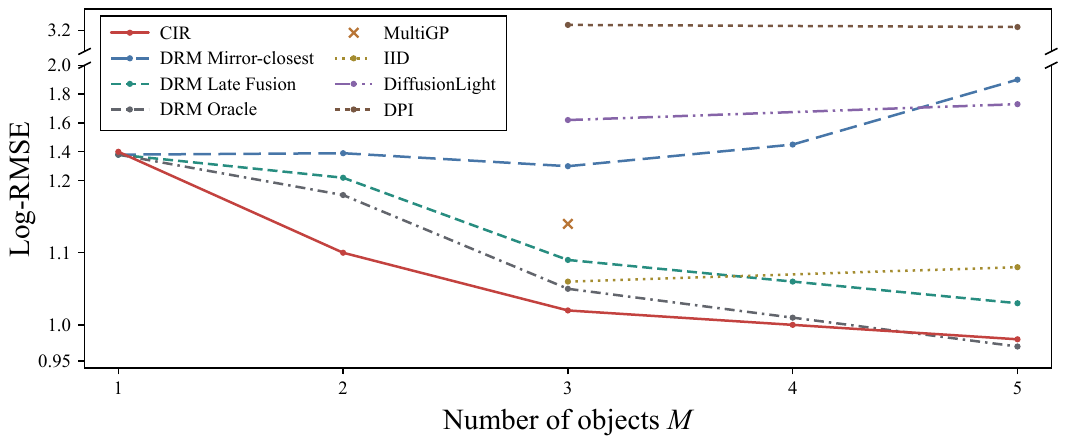}
    \vspace{-2em}
   \caption{Illumination error on COD as objects are added one at a time to the same scene. CIR, trained with two objects, improves with each one and, from two on, is more accurate than every method that does not select with ground truth.}

    \label{fig:accumulation}
\end{figure}

The nested configurations of COD isolate what each added object contributes (\cref{fig:accumulation}). Trained with two objects, CIR improves with every added object, from a log-RMSE of 1.40 with one object to 0.98 with five. With one object, it matches DRM, since its consensus is then its own proposal. From two objects on, it is more accurate than late fusion at every count and than the oracle up to four objects, and it matches the oracle at five, which needs ground truth to choose. Mirror-closest, which selects without ground truth, does not improve as objects are added. IID reaches a higher PSNR and SSIM than CIR but a worse log-RMSE, and its environment maps are visibly less accurate (\cref{fig:qualitative_cod}), since PSNR and SSIM on tone-mapped maps reward smooth estimates~\cite{blau2018perception}. The same trend holds on 30 controlled synthetic scenes (please see the supplementary material).

\subsection{What the weights and the loop contribute}
\label{sec:ablation}

\Cref{tab:ablation} replaces the composition with a simple average of the per-object proposals and, separately, removes the consensus from the trajectories while keeping the composition at the end (SSIM and LPIPS in the supplementary material). On the environment map, both ablations score slightly better than CIR, with a log-RMSE of 1.13 against 1.16. Averaging blurs the proposals toward their mean, and per-pixel metrics favor blurred estimates under uncertainty~\cite{blau2018perception}. In rendering, CIR is the most accurate, relighting spheres with a log-RMSE of 1.08 against 1.15 and 1.14, indicating that it recovers the energy and extent of the light sources more accurately. Without the consensus, the error in re-rendering the input objects rises from 0.53 to 0.67, because each object's reflectance is then estimated under its own proposal, not the final illumination. The composition thus improves the recovered illumination, and the loop makes the recovered reflectance consistent with it.

\subsection{Attribution}
\label{sec:attribution}

\begin{figure}[t]
    \centering
    \includegraphics[width=\columnwidth]{
        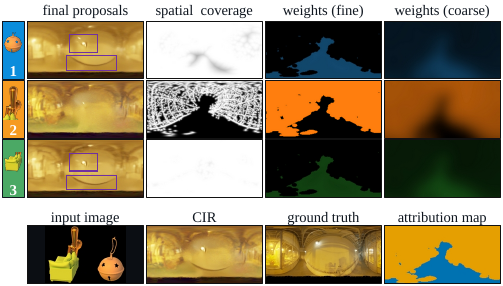
    }
\vspace{-1.8em}

\caption{Complementary evidence across objects. Rows show each object's proposal, coverage, and weights at the finest and coarsest levels. Glossy object~2 supplies fine detail where its normals reach, and the rough objects, mainly object~1, supply the rest, including the boxed wall edge and light source. Bottom: input, CIR, ground truth, and the dominant object at the finest level.}

    \label{fig:attribution}
\end{figure}

\Cref{fig:attribution} shows how CIR draws on complementary objects in a scene from Under One Sun. The second object is glossy and preserves the fine detail of the illumination, but it reflects only part of the environment toward the camera. Outside that part, its final proposal contains false structure and misses a wall edge and a localized light source. The rougher objects, mainly object~1, observe these directions and supply them. The attribution map colors each direction by the object with the largest composition weight at the final step, since the proposals, each conditioned on the consensus, are no longer independent. The weights thus show not only what CIR recovers but which object each part comes from, which a jointly trained network cannot report.

\subsection{Distribution of the recovered illumination}
\label{sec:ambiguity}

Since CIR samples explanations, we also evaluate the distribution of its estimates. Instead of the Gaussian fit in a PCA-reduced space used by Under One Sun~\cite{yoshii2026underonesun}, whose scores depend on the subspace and on an unstable covariance estimate, we use the energy score~\cite{gneiting2007strictly}, a proper scoring rule that rewards both accuracy and calibrated spread. We project the luminance of each sample and of the ground truth onto spherical harmonics up to degree 32, normalized to unit $\ell_2$ norm, and compute over $N=50$ samples
\begin{equation}
\mathrm{ES}=\frac{1}{N}\sum_{i}\big\|\widehat{\mathbf L}^{(i)}-\mathbf L\big\|_2-\frac{1}{2N^2}\sum_{i,j}\big\|\widehat{\mathbf L}^{(i)}-\widehat{\mathbf L}^{(j)}\big\|_2 .
\end{equation}
We use 50 synthetic scenes in two settings, \emph{frequency}, with three complete reflectance maps of different BRDFs, and \emph{spatial}, with one BRDF observed through three complementary regions, and condition on each observation alone or on all three. With all three, CIR matches MultiGP in both settings (Table~\ref{tab:ambiguity_aware}), although MultiGP is trained for three objects and CIR for two. In the spatial setting, CIR is more accurate than MultiGP from every single observation, but its best single observation scores better than all three together, possibly because the combined samples contract more than the added coverage justifies.

\begin{table}[t]
\centering
\caption{Ablations on Under One Sun ($M=3$). \emph{Simple average} directly averages the per-object proposals, and \emph{no consensus} composes only at the end. Both score slightly better on the environment map, whose per-pixel metrics reward blur, but worse in relighting, and \emph{no consensus} degrades reconstruction the most.}

\label{tab:ablation}
\footnotesize
\setlength{\tabcolsep}{2.5pt}
\resizebox{\columnwidth}{!}{%
\begin{tabular}{l cc c cc c cc}
& \multicolumn{2}{c}{Env. map} && \multicolumn{2}{c}{Relighting} && \multicolumn{2}{c}{Reconstruction} \\
\cmidrule{2-3}\cmidrule{5-6}\cmidrule{8-9}
Method & log-RMSE$\downarrow$ & PSNR$\uparrow$ && log-RMSE$\downarrow$ & PSNR$\uparrow$ && log-RMSE$\downarrow$ & PSNR$\uparrow$ \\
\midrule
DRM~\cite{enyo2024drm} mirror-closest  & 1.35 & 13.3 && 1.21 & 16.8 && 0.59 & 22.2 \\
MultiGP~\cite{yoshii2026underonesun}           & 1.25 & 13.6 && 1.15 & 15.8 && \textbf{0.48} & 22.7 \\
\midrule
CIR               & 1.16 & 14.8 && \textbf{1.08} & \textbf{17.5} && 0.53 & \textbf{23.9} \\
\quad simple average & \textbf{1.13} & 15.0 && 1.15 & 16.7 && 0.51 & 23.2 \\
\quad no consensus    & \textbf{1.13} & \textbf{15.1} && 1.14 & 16.8 && 0.67 & 21.5 \\
\end{tabular}%
}
\end{table}

\begin{table}[t]
\centering
\caption{Energy score ($\downarrow$) over 50 synthetic scenes, 50 samples each. \emph{Frequency} uses three observations with different BRDFs, and \emph{spatial} one BRDF observed through three complementary regions. Ranks 1--3 use one observation, ordered by decreasing SH energy or coverage, and All uses all three.}

\label{tab:ambiguity_aware}

\scriptsize
\setlength{\tabcolsep}{4pt}
\renewcommand{\arraystretch}{1.3}

\begin{tabular*}{\columnwidth}{@{\extracolsep{\fill}}llcccc@{}}
Method & Evaluation & Rank 1 & Rank 2 & Rank 3 & All \\
\midrule

\multirow{2}{*}{MultiGP~\cite{yoshii2026underonesun}}
& Frequency & 0.192 & 0.302 & 0.388 & \underline{0.149} \\
& Spatial   & 0.411 & 0.596 & 0.824 & 0.395 \\

\midrule

\multirow{2}{*}{CIR}
& Frequency & 0.185 & 0.395 & 0.501 & \textbf{0.148} \\
& Spatial   & \textbf{0.367} & 0.437 & 0.635 & \underline{0.391} \\

\end{tabular*}
\end{table}

\section{Conclusion}
\label{sec:conclusion}

Every object in a scene records part of the light, and CIR shows that these parts can be composed without learning how. Learning is needed only to invert the appearance of each object, the part of the problem that is ill-posed. How much each object can be trusted, at every frequency and direction, follows from image formation. Deriving the composition rather than learning it is what frees CIR from a fixed number of objects, makes every part of the result traceable to the objects that supplied it, and lets accuracy grow with each object added to a real scene, including at counts never seen in training. The same division, learned inference for each observation and a composition derived from physics across them, may extend to other problems in which a scene is seen through many imperfect measurements.

\vspace{-8pt}
\paragraph{Limitations.}
CIR assumes known shape, homogeneous reflectance, and distant illumination, and ignores interreflection between objects. Extending it to textured objects, e.g., by treating each region of uniform material as its own object, would bring it closer to unconstrained scenes.

\section*{Acknowledgements}

This work was in part supported by JSPS KAKENHI 26H02534 and JST JPMJAP2305. We thank Raito Shibasaki for helping dataset preparation. This work was conducted while the first author was an intern at Kyoto University.


{
    \small
    \bibliographystyle{ieeenat_fullname}
    \bibliography{main}
}

\clearpage
\appendix

\raggedbottom
\renewcommand{\topfraction}{1.0}
\renewcommand{\bottomfraction}{1.0}
\renewcommand{\textfraction}{0.0}
\renewcommand{\floatpagefraction}{0.5}
\renewcommand{\dblfloatpagefraction}{0.5}

\section{Calibration and Implementation of Precision Weights}
\label{sec:supp_calibration}

The precision weights $\pi^{m}(\ell,\omega)$ reflect how much information each object provides about the illumination at different frequencies and directions. They depend on the frequency response of the material's BRDF and the spatial coverage of the object's visible surface. In this section, we describe how these two components are calibrated and implemented.

\paragraph{BRDF frequency response.}
First, we estimate the SH response of the Disney BRDF
through rendering. For each reflectance $\Psi$ in the table, we perturb a constant
illumination by a spherical harmonic $Y_{\ell 0}$:
\begin{equation}
L^\pm_{\ell 0}=1\pm\varepsilon Y_{\ell 0},
\qquad
\Delta R_{\Psi,\ell 0}
=
\frac{
\mathcal R_\Psi(L^+_{\ell 0})
-
\mathcal R_\Psi(L^-_{\ell 0})
}{2\varepsilon},
\end{equation}
where $\mathcal R_\Psi$ denotes rendering with reflectance $\Psi$, followed by reparameterization into reflected-direction coordinates.

Then, we estimate the squared diagonal SH response by projecting the
rendered difference onto the injected harmonic:
\begin{equation}
\widehat K_\Psi(\ell)
=
\frac{1}{3}
\sum_{c\in\{R,G,B\}}
\left|
\frac{
\langle\Delta R_{\Psi,\ell 0,c},Y_{\ell 0}\rangle
}{
\langle Y_{\ell 0},Y_{\ell 0}\rangle
}
\right|^2.
\label{eq:supp_sh_response}
\end{equation}
The calibration uses $q=0$ for each degree and averages the
squared responses over RGB channels. This estimates the same mode transfer
rather than the total energy redistributed across all SH modes, but it still approximates the squared transfer of the convolution model.

\paragraph{Bandwise transfer calibration.}
We also measure the spectral
sensitivity $S_b(\ell)$ of each pyramid band. We inject small
multiplicative perturbations
$L^\pm=\exp(\pm\varepsilon Y_{\ell q})$ into the actual
multiplicative pyramid and estimate each band's response by
centered finite differences, averaging over orders $q$.

The frequency response of material $\Psi$ for band $b$ is
then computed as
\begin{equation}
T_b^{\mathrm{raw}}(\Psi)
=
\frac{
\sum_{\ell=0}^{L_{\max}}
(2\ell+1)S_b(\ell)\widehat K_\Psi(\ell)
}{
\sum_{\ell=0}^{L_{\max}}
(2\ell+1)S_b(\ell)
}.
\label{eq:supp_band_transfer}
\end{equation}

We tabulate these bandwise responses on a
$15\times11\times11$ grid of roughness, metallicness, and specular
strength, with $L_{\max}=32$. Calibration uses a white base color
and $\varepsilon=0.03$. At inference, we interpolate the five
bandwise responses trilinearly using the current estimate of
each object's terminal reflectance.

\paragraph{Spatial coverage.}
We approximate the angular extent of reflection using a
Gaussian whose width is calibrated from the same
measured SH responses. For each material, we fit
$\rho_\Psi$ to the DC-normalized transfer magnitude:
\begin{equation}
\rho_\Psi
=
\underset{\rho\geq0}{\arg\min}
\sum_{\ell=1}^{L_{\max}}
\left[
\sqrt{
\frac{\widehat K_\Psi(\ell)}
{\widehat K_\Psi(0)}
}
-
\exp\left(
-\frac{\ell(\ell+1)\rho^2}{2}
\right)
\right]^2.
\label{eq:supp_spatial_fit}
\end{equation}
The fitted widths are stored in the table and interpolated
trilinearly alongside the frequency responses.

Each visible normal $\mathbf n$ of object $m$ defines a reflected direction $r(\mathbf n)$ so we place a Gaussian lobe around each reflected direction, with this $\rho_\Psi$. The object's spatial coverage is the pointwise maximum of these lobes:
\[
d_m(\omega)=
\max_{\mathbf n\in\mathcal V_m}
\exp\left(
-\frac{\angle(\omega,r(\mathbf n))^2}{2\rho_m^2}
\right),
\]

\paragraph{Pyramid scales.}
The five levels use Gaussian scales
$(0,1.5,3,6,15)$ pixels, with zero corresponding to an
unfiltered one. Filtering is performed on the
equirectangular grid using separable Gaussians with
$\sin\theta$ area weighting.

These filters approximate spherical Gaussian smoothing but
are not exactly isotropic in spherical harmonics, so that is why
we measure their band sensitivities $S_b(\ell)$ numerically.

\section{Training Details}
\label{sec:supp_training}
\label{sec:training}

\paragraph{Architectures.}
Instead of the joint three-object input architecture of Under One Sun's MultiGP~\cite{yoshii2026underonesun}, RefNet and IllNet take two tokens, the reflectance map of the current object and the consensus rendered as a mirror, which exchange information through axial attention at matching surface normals, so no dimension of any network depends on $M$. RefNet is an encoder-only U-ViT with widths $(96,192,384)$, embedding width 384, and $(2,2)$ encoder transition blocks. IllNet is an encoder-decoder U-ViT with widths $(96,192,384,768)$, embedding width 768, and $(2,2,3)$ encoder transition blocks. Both follow MultiGP and U-ViT3D~\cite{han2025generative}, with patch size two, six attention heads, eight middle blocks, and transformer dropout 0.1. RefNet receives the step $k$. IllNet conditions the object token on the reflectance displacement $\widehat\Psi^{(m,k)}-\Psi_0$ and the consensus token on zero displacement as it should technically represent a mirror map. LightPropNet is a U-Net with base width 128, channel multipliers $(1,2,3,4,5,6)$, two residual blocks per encoder level and three per decoder level, single-head attention at downsampling factors $(8,16,32)$, and no dropout. It reads the current reflectance map and the reflectance displacement, without the consensus.

\paragraph{Resolutions.}
Reflectance maps are $128\times128$ grids indexed by surface normal, and environment maps are $128\times256$ grids indexed by incident direction. 

\paragraph{Losses.}
From DRM~\cite{enyo2024drm} we inherit :
\begin{align}
\mathcal L_{\mathrm{refmap}}
&=\mathbb E\left[\left\|\epsilon_{\theta_i}^{m,k}
-\left(\mathcal R(L,\Psi^{(m,k-1)})-L_r^{(m,k)}\right)\right\|_2^2\right],\\
\mathcal L_{\mathrm{refcode}}
&=\tfrac12\,\mathbb E\left[\|\widehat\Psi^{(m,K)}-\Psi^m\|_2^2
+\|\widehat\Psi^{(m,k)}-\Psi^{(m,k)}\|_2^2\right],
\end{align}
where $\mathcal R$ renders a reflectance map from an illumination and a reflectance. The proposals and the consensus are supervised with :
\begin{equation}
\mathcal L_{\mathrm{prop}}
=\mathbb E\left[d_{\mathbb S^2}\!\left(\widehat L^{(m,k)},L\right)\right],
\qquad
\mathcal L_{\mathrm{cons}}
=\mathbb E\left[d_{\mathbb S^2}\!\left(C_k,L\right)\right],
\end{equation}
where
\begin{equation}
d_{\mathbb S^2}(A,B)
=
\int_{\mathbb S^2}
\left|\phi(A(\omega))-\phi(B(\omega))\right|^2 d\omega,
\end{equation}
with $\phi(x)=\log(1+x)$ during stages 2 and 3
and $\phi(x)=\log(x+10^{-4})$ during stage 4. The objective is $\lambda_1\mathcal L_{\mathrm{refmap}}+\lambda_2\mathcal L_{\mathrm{refcode}}+\lambda_3\mathcal L_{\mathrm{prop}}+\lambda_4\mathcal L_{\mathrm{cons}}$, with weights per stage in \cref{tab:supp_training_stages}.

\paragraph{Data.}
We render synthetic reflectance maps with Mitsuba 3~\cite{jakob2022mitsuba3} using HDR illuminations from Laval Indoor and Poly Haven (1,730 training and 432 validation). Materials, camera azimuths, and radiometric levels are randomly sampled. The initial DRM stage uses one object per scene, while subsequent stages use two objects sharing the same illumination, view, and diffusion progress, but with independently sampled materials. We train with batches of four scenes, corresponding to eight objects per batch in the multi-object stages. Training uses procedural spheres without inter-object occlusions, cast shadows, or interreflections. Since reflectance maps have full angular support, spatial coverage during training is uniform.

\paragraph{Stages and optimization.}
Training all networks at once is unstable, as each network changes the input distribution seen by the others. We therefore train in four stages (\cref{tab:supp_training_stages}). Stage~1 trains RefNet and IllNet on single-object DRM trajectories with a zero consensus token. This is the longest stage, requiring approximately 3,000 epochs over 6 days on a single NVIDIA A100 GPU. Stage~2 trains LightPropNet with $M_{\mathrm{train}}=2$, requiring 500 epochs over 2--3 days on one A100. Stage~3 adapts RefNet and IllNet to consensus conditioning with LightPropNet frozen, taking another 500 epochs and 2--3 days on one A100. Stage~4 freezes the three networks and trains their corrective copies on model-generated trajectories. This on-policy stage requires running out the sampler without gradients from the initial observation to a randomly selected trajectory step and takes approximately 3 days for 50 epochs on three A100 GPUs. All stages use AdamW with $\beta=(0.9,0.999)$, $\epsilon=10^{-8}$, weight decay 0.01, a 5,000-step linear warmup, and a maximum EMA decay of 0.9999.

\begin{table}[t]
\centering
\scriptsize
\setlength{\tabcolsep}{2pt}
\renewcommand{\arraystretch}{1.05}

\resizebox{\columnwidth}{!}{%
\begin{tabular}{@{}clcccc@{}}
\toprule
Stage & Optimized components & $M$ & LR & Batch
& $(\lambda_1,\lambda_2,\lambda_3,\lambda_4)$ \\
\midrule
1 & RefNet, IllNet
  & 1 & $5\times10^{-5}$ & 10 & $(10,0.1,0,0)$ \\

2 & LightPropNet
  & 2 & $5\times10^{-5}$ & 4 & $(0,0,0.01,0.01)$ \\

3 & RefNet, IllNet
  & 2 & $5\times10^{-6}$ & 4 & $(10,0.1,0,0)$ \\

4 & Corrective copies and gate
  & 2 & $10^{-5}$ & 4 & $(10,0.1,0.005,0.005)$ \\
\bottomrule
\end{tabular}%
}

\caption{
Training stages. The loss weights apply to the reflectance-map,
reflectance, proposal, and consensus losses.
Batch sizes are scenes per GPU.
The base networks are frozen in Stage~4.
}
\label{tab:supp_training_stages}
\end{table}

\paragraph{Consensus mixture.}
During inference, the consensus $C_k$ is iteratively composed from the model's own imperfect proposals and fed back into subsequent denoising steps, allowing errors to accumulate over the trajectory. Training only with ground-truth illumination would therefore leave the networks unprepared for these errors. Following diffusion self-conditioning~\cite{chen2023iclr-analog} and its structured extension in Ouroboros3D~\cite{Wen_2025_CVPR}, which feed detached model predictions back into the denoiser and randomly drop them during training, we draw the training consensus in Stage~3 from :
\begin{equation}
\widetilde C_k\sim
p_0(\tau)\,\delta_{\mathbf 0}
+p_{\mathrm{deg}}(\tau)\,q_{\mathrm{deg}}(\cdot\mid L)
+p_{\mathrm{self}}(\tau)\,q_\Theta(\cdot),
\label{eq:supp_curriculum}
\end{equation}
where $\tau$ is the progress along the reverse trajectory. The three components are no consensus, a degraded ground truth, and a detached one-step consensus predicted by the current model from the degraded one. The degradation applies spatially varying multiplicative and additive perturbations to the linear radiance, including chromatic variation, global darkening, and local dark patches, followed by downsampling and upsampling that depend on $\tau$ and an optional elliptical blur. The probabilities $(p_0,p_{\mathrm{deg}},p_{\mathrm{self}})$ are $(0.50,0.30,0.20)$ for $\tau<0.25$ and $(0.45,0.25,0.30)$ otherwise.

\paragraph{Corrective training.}
One-step self-conditioning does not expose the networks to errors accumulated over a whole trajectory. Inspired by correction training~\cite{ahn2026correction}, in Stage~4 we freeze RefNet, IllNet, and LightPropNet, and train copies of them initialized from their weights, together with a shared scalar gate initialized to zero that blends each corrective prediction with the current prediction. For each training sample, we run the current corrected model without gradients, with two corrective passes per step, to a random step $k$,
\begin{equation}
\widetilde Z_k
=\left(\widetilde L_r^{(1:M,k)},\widetilde C_k\right)
\sim p_\Theta(Z_k\mid Z_K).
\end{equation}
At $\widetilde Z_k$, the frozen networks predict the next step, one corrective pass refines it, and the result is supervised toward the ground truth path,
\begin{equation}
\mathcal L_{\mathrm{refmap}}^{\mathrm{corr}}
=\left\|\Delta_\theta^{(m,k)}-\left(L_{r}^{(m,k-1)}-\widetilde L_r^{(m,k)}\right)\right\|_2^2,
\end{equation}
where $L_r^{(m,k-1)}$ is the ground truth reflectance map at step $k-1$. The reflectance, proposal, and consensus losses are unchanged. Only the corrective copies and the gate receive gradients, so the base model stays intact. At inference, the final model applies two corrective passes at each step.

\section{Additional Results}
\label{sec:supp_qualitative}
\label{sec:supp_cod}

\begin{table}[!htbp]
\centering
\scriptsize
\setlength{\tabcolsep}{3pt}

\resizebox{\columnwidth}{!}{%
\begin{tabular}{lccccc}
Method & $M$ & log-RMSE $\downarrow$ & PSNR $\uparrow$
       & SSIM $\uparrow$ & LPIPS $\downarrow$ \\
\midrule


DiffusionLight~\cite{phongthawee2024diffusionlight}
& 1 & 1.60 & 11.5 & \codsecond{0.40} & \codbest{0.63} \\

DPI~\cite{lyu2023dpi}
& 1 & 3.43 & \codsecond{12.2} & \codsecond{0.40} & 0.67 \\

DRM~\cite{enyo2024drm} mirror-closest
& 1 & \codsecond{1.38} & 11.8 & 0.30 & \codsecond{0.65} \\

DRM~\cite{enyo2024drm} late fusion
& 1 & \codsecond{1.38} & 11.8 & 0.30 & \codsecond{0.65} \\

MultiGP~\cite{yoshii2026underonesun}
& 1 & \codbest{1.35} & \codbest{13.3}
& \codbest{0.41} & \codsecond{0.65} \\

\rowcolor{cirblue}
\textbf{CIR (Ours)}
& 1 & 1.40 & 12.1 & 0.38 & \codsecond{0.65} \\

\textbf{CIR} + StableNormal~\cite{stablenormal}
& 1 & 1.51 & 10.9 & 0.34 & 0.67 \\

\cmidrule(lr){1-6}

\codrefname{IID~\cite{kocsis2024iid}}
& 1 & \codref{1.12} & \codref{13.8}
& \codref{0.50} & \codref{0.71} \\

\codrefname{DRM~\cite{enyo2024drm} oracle}
& 1 & \codref{1.38} & \codref{11.8}
& \codref{0.30} & \codref{0.65} \\

\midrule


DiffusionLight~\cite{phongthawee2024diffusionlight}
& 2 & 1.61 & 11.4 & 0.38 & \codbest{0.63} \\

DPI~\cite{lyu2023dpi}
& 2 & 3.20 & 12.3 & \codsecond{0.42}
& \codsecond{0.65} \\

DRM~\cite{enyo2024drm} mirror-closest
& 2 & 1.39 & 11.7 & 0.29 & 0.67 \\

DRM~\cite{enyo2024drm} late fusion
& 2 & 1.22 & 12.1 & 0.30 & \codsecond{0.65} \\

MultiGP~\cite{yoshii2026underonesun}
& 2 & \codsecond{1.16} & \codbest{13.8}
& \codbest{0.44} & 0.66 \\

\rowcolor{cirblue}
\textbf{CIR (Ours)}
& 2 & \codbest{1.10} & \codsecond{12.9}
& 0.39 & 0.66 \\

\textbf{CIR} + StableNormal~\cite{stablenormal}
& 2 & 1.27 & 11.7 & 0.34 & 0.68 \\

\cmidrule(lr){1-6}

\codrefname{IID~\cite{kocsis2024iid}}
& 2 & \codref{1.07} & \codref{14.1}
& \codref{0.50} & \codref{0.72} \\

\codrefname{DRM~\cite{enyo2024drm} oracle}
& 2 & \codref{1.18} & \codref{12.6}
& \codref{0.30} & \codref{0.66} \\

\midrule


DiffusionLight~\cite{phongthawee2024diffusionlight}
& 3 & 1.62 & 11.7 & 0.37 & \codbest{0.63} \\

DPI~\cite{lyu2023dpi}
& 3 & 3.25 & 12.0 & \codsecond{0.41}
& \codbest{0.63} \\

DRM~\cite{enyo2024drm} mirror-closest
& 3 & 1.30 & 11.9 & 0.30 & 0.66 \\

DRM~\cite{enyo2024drm} late fusion
& 3 & \codsecond{1.09} & 12.8 & 0.33
& \codbest{0.63} \\

MultiGP~\cite{yoshii2026underonesun}
& 3 & 1.14 & \codbest{14.1}
& \codbest{0.46} & \codbest{0.63} \\

\rowcolor{cirblue}
\textbf{CIR (Ours)}
& 3 & \codbest{1.02} & \codsecond{13.3}
& 0.39 & \codsecond{0.64} \\

\textbf{CIR} + StableNormal~\cite{stablenormal}
& 3 & 1.20 & 11.8 & 0.34 & 0.69 \\

\cmidrule(lr){1-6}

\codrefname{IID~\cite{kocsis2024iid}}
& 3 & \codref{1.06} & \codref{14.2}
& \codref{0.51} & \codref{0.71} \\

\codrefname{DRM~\cite{enyo2024drm} oracle}
& 3 & \codref{1.05} & \codref{13.1}
& \codref{0.32} & \codref{0.63} \\

\midrule


DiffusionLight~\cite{phongthawee2024diffusionlight}
& 4 & 1.66 & 11.5 & 0.36 & \codbest{0.64} \\

DPI~\cite{lyu2023dpi}
& 4 & 3.14 & 11.8 & \codbest{0.41}
& \codbest{0.64} \\

DRM~\cite{enyo2024drm} mirror-closest
& 4 & 1.45 & 11.4 & 0.29 & \codsecond{0.66} \\

DRM~\cite{enyo2024drm} late fusion
& 4 & \codsecond{1.06} & \codsecond{13.0}
& 0.33 & \codbest{0.64} \\

\rowcolor{cirblue}
\textbf{CIR (Ours)}
& 4 & \codbest{1.00} & \codbest{13.4}
& \codsecond{0.40} & \codsecond{0.66} \\

\textbf{CIR} + StableNormal~\cite{stablenormal}
& 4 & 1.17 & 12.1 & 0.35 & 0.70 \\

\cmidrule(lr){1-6}

\codrefname{IID~\cite{kocsis2024iid}}
& 4 & \codref{1.08} & \codref{14.1}
& \codref{0.51} & \codref{0.70} \\

\codrefname{DRM~\cite{enyo2024drm} oracle}
& 4 & \codref{1.01} & \codref{13.6}
& \codref{0.33} & \codref{0.64} \\

\midrule


DiffusionLight~\cite{phongthawee2024diffusionlight}
& 5 & 1.73 & 11.2 & 0.34 & 0.65 \\

DPI~\cite{lyu2023dpi}
& 5 & 3.23 & 11.9 & \codbest{0.40}
& \codsecond{0.64} \\

DRM~\cite{enyo2024drm} mirror-closest
& 5 & 1.90 & 11.4 & 0.29 & 0.65 \\

DRM~\cite{enyo2024drm} late fusion
& 5 & \codsecond{1.03} & \codsecond{13.3}
& 0.34 & \codbest{0.63} \\

\rowcolor{cirblue}
\textbf{CIR (Ours)}
& 5 & \codbest{0.98} & \codbest{13.7}
& \codbest{0.40} & 0.65 \\

\textbf{CIR} + StableNormal~\cite{stablenormal}
& 5 & 1.15 & 12.2 & \codsecond{0.35} & 0.69 \\

\cmidrule(lr){1-6}

\codrefname{IID~\cite{kocsis2024iid}}
& 5 & \codref{1.08} & \codref{14.1}
& \codref{0.51} & \codref{0.70} \\

\codrefname{DRM~\cite{enyo2024drm} oracle}
& 5 & \codref{0.97} & \codref{13.8}
& \codref{0.34} & \codref{0.63} \\

\end{tabular}%
}

\caption{Illumination accuracy on COD with one to five objects, averaged over five seeds. Gray values in parentheses are references, not baselines: IID was designed for intrinsic image decomposition, and the DRM oracle selects with ground truth. CIR improves with each added object and has the lowest log-RMSE of all non-oracle methods for $M\ge3$, while remaining competitive in PSNR and LPIPS. IID reaches a higher PSNR and SSIM but a worse LPIPS, improves little with more objects, and recovers visibly less faithful illumination (\cref{fig:qualitative_additional_cod}). With normals estimated by StableNormal instead of ground truth, CIR is moderately less accurate but still improves as objects are added.}

\label{tab:cod}
\end{table}

\begin{figure*}[t]
\centering

\begingroup

\def\figgap{\hspace{0.001830986\textwidth}}

\def\figheader#1{%
    \makebox[0.122515091\textwidth][c]{\scriptsize #1}%
}

\noindent
\hbox to \textwidth{%
    \hspace*{0.001408451\textwidth}%
    \makebox[0.126760563\textwidth][c]{\scriptsize Inputs}%
    \figgap
    \figheader{IID~\cite{kocsis2024iid}}%
    \figgap
    \figheader{DiffusionLight~\cite{phongthawee2024diffusionlight}}%
    \figgap
    \figheader{DPI~\cite{lyu2023dpi}}%
    \figgap
    \figheader{DRM~\cite{enyo2024drm}}%
    \figgap
    \figheader{MultiGP~\cite{yoshii2026underonesun}}%
    \figgap
    \figheader{\textbf{CIR}}%
    \figgap
    \figheader{GT}%
    \hfil
}

\par\vspace{2pt}

\includegraphics[
    width=\textwidth
]{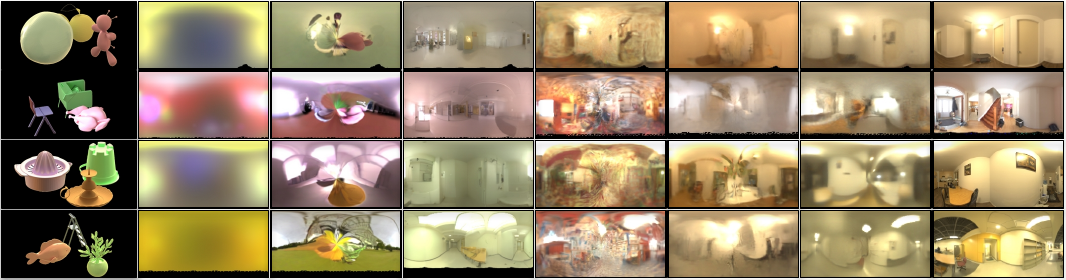}

\endgroup

\vspace{-6pt}

\caption{Additional recovered illumination on Under One Sun, each shown at the global scale closest to the ground truth. For DRM, we show
the oracle selection. IID still mainly recovers low-frequency illumination, MultiGP produces competitive reconstructions but CIR more accurately recovers the spatial locations of light sources and preserves finer illumination structures.}

\label{fig:qualitative_additional_underonesun}

\end{figure*}

\begin{figure*}[t]
\centering
\begingroup

\def\figgap{\hspace{0.001830986\textwidth}}

\def\figheader#1{%
    \makebox[0.122520423\textwidth][c]{\scriptsize #1}%
}

\noindent
\hbox to \textwidth{%
    \hspace*{0.001408451\textwidth}%
    \makebox[0.126760563\textwidth][c]{\scriptsize Inputs}%
    \figgap
    \figheader{IID~\cite{kocsis2024iid}}%
    \figgap
    \figheader{DiffusionLight~\cite{phongthawee2024diffusionlight}}%
    \figgap
    \figheader{DPI~\cite{lyu2023dpi}}%
    \figgap
    \figheader{DRM~\cite{enyo2024drm}}%
    \figgap
    \figheader{MultiGP~\cite{yoshii2026underonesun}}%
    \figgap
    \figheader{\textbf{CIR}}%
    \figgap
    \figheader{GT}%
    \hfil
}

\par\vspace{2pt}

\includegraphics[width=\textwidth]{
    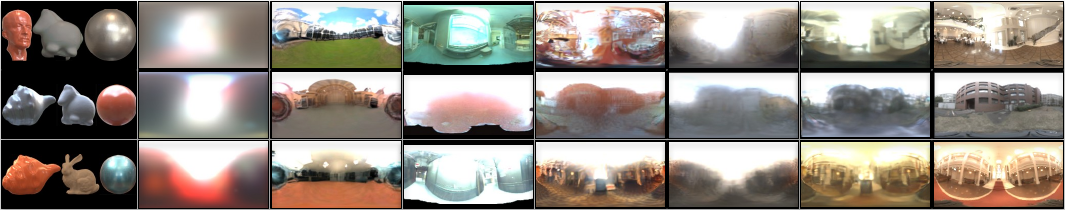
}

\endgroup

\vspace{-3pt}

\caption{Additional recovered illumination on nLMVS,
each shown at the global scale closest to the ground truth.
For DRM, we show the oracle selection.
In the first row, CIR more accurately localizes the bright light source
in the left region of the environment map.
In the second row, DRM recovers a very plausible illumination structure
but exhibits a strong red color cast, whereas CIR better preserves
the overall color distribution.}

\label{fig:qualitative_additional_nlmvs}

\end{figure*}

\begin{figure*}[t]
\centering

\begingroup

\def\codgap{\hspace{0.001831\textwidth}}

\def\codheader#1{%
    \makebox[0.126999\textwidth][c]{\scriptsize #1}%
}

\noindent
\hbox to \textwidth{%
    \hspace*{0.001408\textwidth}%
    \makebox[0.095375\textwidth][c]{\scriptsize Inputs}%
    \codgap
    \codheader{IID~\cite{kocsis2024iid}}%
    \codgap
    \codheader{DiffusionLight~\cite{phongthawee2024diffusionlight}}%
    \codgap
    \codheader{DPI~\cite{lyu2023dpi}}%
    \codgap
    \codheader{DRM~\cite{enyo2024drm}}%
    \codgap
    \codheader{MultiGP~\cite{yoshii2026underonesun}}%
    \codgap
    \codheader{\textbf{CIR}}%
    \codgap
    \codheader{GT}%
    \hfil
}

\par\vspace{2pt}

\includegraphics[
    width=\textwidth
]{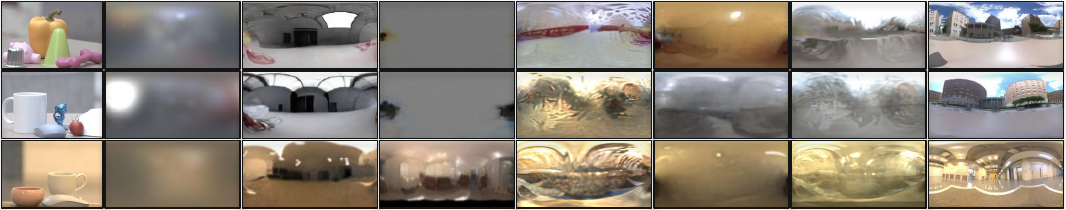}

\endgroup

\vspace{-3pt}

\caption{Additional recovered illumination examples on COD, each shown at the global scale closest to the ground truth. For DRM, we show the oracle selection, and for MultiGP, the nested three-object configuration. The indoor scene is challenging due to multiple nearby light sources. CIR better recovers and distinguishes these sources, especially resolving the four small light halos near the center of the environment map. DiffusionLight produces visually plausible illumination but hallucinates completely the light source configuration.
}

\label{fig:qualitative_additional_cod}

\end{figure*}

\paragraph{Qualitative comparison.}
The additional visual results on Under One Sun (\cref{fig:qualitative_additional_underonesun}), nLMVS (\cref{fig:qualitative_additional_nlmvs}), and COD (\cref{fig:qualitative_additional_cod}) further highlight CIR's ability to recover more faithful and detailed illumination than existing methods. IID produces overly blurred illumination estimates, capturing only low-frequency structures. DiffusionLight, despite generating plausible illumination, hallucinates completely light source configurations that do not correspond to the actual scene. In contrast, CIR better recovers the spatial distribution, sharpness, and colors of light sources across both synthetic and real-world scenes.


\begin{figure*}[t]
\centering

\begingroup

\def\nlmvsinput#1{%
    \makebox[0.141\textwidth][c]{\scriptsize #1}%
}

\def\nlmvsheader#1{%
    \makebox[0.21475\textwidth][c]{\scriptsize #1}%
}

\noindent
\hbox to \textwidth{%
    \nlmvsinput{Inputs}%
    \nlmvsheader{CIR simple average}%
    \nlmvsheader{CIR zero consensus}%
    \nlmvsheader{\textbf{CIR}}%
    \nlmvsheader{GT}%
}

\par\vspace{2pt}

\includegraphics[
    width=\textwidth
]{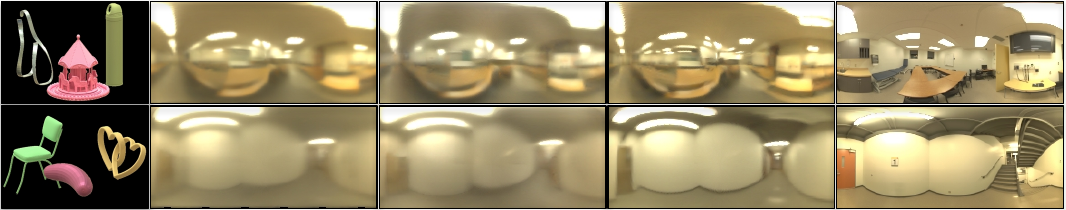}

\endgroup

\vspace{-3pt}

\caption{
Visual results on Under One Sun for the ablations. As discussed in the main paper, both ablations produce slightly blurrier illumination estimates. Furthermore, the zero-consensus ablation exhibits less consistent color and intensity estimates compared to the ground truth, which negatively impacts reconstruction quality.
}

\label{fig:qualitative_additional_ablations}

\end{figure*}

\begin{table}[!t]
\centering
\scriptsize
\setlength{\tabcolsep}{2.5pt}
\renewcommand{\arraystretch}{0.85}

\resizebox{\columnwidth}{!}{%
\begin{tabular}{@{}llcccc@{}}
Probe & Method & log-RMSE $\downarrow$ & PSNR $\uparrow$
      & SSIM $\uparrow$ & LPIPS $\downarrow$ \\
\midrule


\multirow{5}{*}{Diffuse}
 & DRM~\cite{enyo2024drm} mirror-closest
 & 0.74 & 22.0 & 0.92 & 0.14 \\

 & MultiGP~\cite{yoshii2026underonesun}
 & \textbf{0.50} & 21.9 & \textbf{0.96} & 0.12 \\

 & CIR simple average
 & 0.57 & 22.3 & \underline{0.95} & \underline{0.11} \\

 & CIR no consensus
 & 0.56 & \underline{22.4} & \underline{0.95} & \underline{0.11} \\

\rowcolor{cirblue}
 & \textbf{CIR (Ours)}
 & \underline{0.55} & \textbf{23.3} & \underline{0.95} & \textbf{0.10} \\

\midrule


\multirow{5}{*}{Mirror}
 & DRM~\cite{enyo2024drm} mirror-closest
 & \underline{2.03} & \underline{13.7} & 0.39 & 0.51 \\

 & MultiGP~\cite{yoshii2026underonesun}
 & 2.21 & 12.4 & 0.43 & 0.50 \\

 & CIR simple average
 & 2.16 & 13.4 & \textbf{0.49} & \underline{0.47} \\

 & CIR no consensus
 & 2.14 & 13.4 & \underline{0.48} & \underline{0.47} \\

\rowcolor{cirblue}
 & \textbf{CIR (Ours)}
 & \textbf{2.02} & \textbf{14.1} & \underline{0.48} & \textbf{0.45} \\

\midrule


\multirow{5}{*}{$r=0.05$}
 & DRM~\cite{enyo2024drm} mirror-closest
 & \underline{1.56} & \underline{13.8} & 0.41 & 0.51 \\

 & MultiGP~\cite{yoshii2026underonesun}
 & 1.63 & 12.4 & 0.44 & 0.49 \\

 & CIR simple average
 & 1.58 & 13.5 & \textbf{0.51} & \underline{0.46} \\

 & CIR no consensus
 & 1.58 & 13.5 & 0.49 & \underline{0.46} \\

\rowcolor{cirblue}
 & \textbf{CIR (Ours)}
 & \textbf{1.48} & \textbf{14.1} & \underline{0.50} & \textbf{0.45} \\

\midrule


\multirow{5}{*}{$r=0.1$}
 & DRM~\cite{enyo2024drm} mirror-closest
 & 1.37 & \underline{14.1} & 0.47 & 0.48 \\

 & MultiGP~\cite{yoshii2026underonesun}
 & 1.37 & 12.7 & 0.50 & 0.47 \\

 & CIR simple average
 & \underline{1.33} & 13.9 & \textbf{0.56} & \underline{0.43} \\

 & CIR no consensus
 & \underline{1.33} & 13.9 & 0.54 & \underline{0.43} \\

\rowcolor{cirblue}
 & \textbf{CIR (Ours)}
 & \textbf{1.25} & \textbf{14.5} & \underline{0.55} & \textbf{0.41} \\

\midrule


\multirow{5}{*}{$r=0.2$}
 & DRM~\cite{enyo2024drm} mirror-closest
 & 1.14 & \underline{15.2} & 0.64 & 0.39 \\

 & MultiGP~\cite{yoshii2026underonesun}
 & 1.08 & 13.9 & \underline{0.65} & 0.40 \\

 & CIR simple average
 & 1.06 & 15.1 & \textbf{0.70} & \underline{0.34} \\

 & CIR no consensus
 & \underline{1.05} & 15.1 & \textbf{0.70} & \underline{0.34} \\

\rowcolor{cirblue}
 & \textbf{CIR (Ours)}
 & \textbf{1.00} & \textbf{15.8} & \textbf{0.70} & \textbf{0.33} \\

\midrule


\multirow{5}{*}{$r=0.4$}
 & DRM~\cite{enyo2024drm} mirror-closest
 & 0.89 & 17.5 & 0.84 & 0.27 \\

 & MultiGP~\cite{yoshii2026underonesun}
 & \textbf{0.73} & 16.5 & \underline{0.85} & 0.26 \\

 & CIR simple average
 & 0.76 & 17.5 & \textbf{0.87} & \underline{0.22} \\

 & CIR no consensus
 & \underline{0.75} & \underline{17.6} & \textbf{0.87} & \underline{0.22} \\

\rowcolor{cirblue}
 & \textbf{CIR (Ours)}
 & \textbf{0.73} & \textbf{18.4} & \textbf{0.87} & \textbf{0.21} \\

\midrule


\multirow{5}{*}{$r=0.8$}
 & DRM~\cite{enyo2024drm} mirror-closest
 & 0.75 & 21.0 & 0.92 & 0.15 \\

 & MultiGP~\cite{yoshii2026underonesun}
 & \textbf{0.51} & 21.0 & \textbf{0.95} & \underline{0.12} \\

 & CIR simple average
 & 0.58 & 21.4 & \textbf{0.95} & \textbf{0.11} \\

 & CIR no consensus
 & 0.57 & \underline{21.5} & \textbf{0.95} & \textbf{0.11} \\

\rowcolor{cirblue}
 & \textbf{CIR (Ours)}
 & \underline{0.56} & \textbf{22.4} & \underline{0.94} & \textbf{0.11} \\

\end{tabular}%
}

\caption{
Rendering-based evaluation across seven probe materials on Under One Sun predictions.
CIR achieves the lowest log-RMSE for specular probes, with increasingly pronounced improvements over simple average and no-consensus ablations as roughness decreases.
The improvements highlight the benefit of composition and consensus conditioning for recovering high-frequency illumination details.
$r$ denotes rough-conductor roughness.
}
\label{tab:probe_materials}
\end{table}

\paragraph{Quantitative evaluation on COD.}
\Cref{tab:cod} reports the full results on COD as the number of objects increases from one to five. CIR consistently benefits from additional observations, with its log-RMSE decreasing monotonically from 1.40 to 0.98, corresponding to a 30\% reduction. MultiGP also achieves competitive results with up to three objects, particularly in PSNR and SSIM, but its estimates do not always faithfully reproduce the structure of light sources, as illustrated in \cref{fig:qualitative_additional_cod}. CIR achieves lower log-RMSE than MultiGP from two objects, while remaining competitive in PSNR and LPIPS. Unlike MultiGP, which is limited to three objects by its architecture, CIR continues to improve up to five objects despite being trained with only two.

\paragraph{Interpreting pixel-level metrics.}
We also see that IID achieves the highest PSNR and SSIM across all object counts, despite producing visually less faithful illumination estimates, as illustrated in \cref{fig:qualitative_additional_cod}. This discrepancy highlights a limitation of pixel-level evaluation. For a fixed dynamic range, maximizing PSNR is equivalent to minimizing the mean squared error for an individual prediction. When multiple illuminations are compatible with the same observation, the estimate minimizing the expected squared error is their conditional average. Such averaging can attenuate or spread localized light sources, resulting in less faithful illumination structures. Similarly, SSIM measures local structural similarity but does not explicitly evaluate the localization, sharpness, or intensity of individual light sources. While PSNR and SSIM remain important metrics for quantitative comparison, the qualitative results of IID and, to a lesser extent, MultiGP illustrate why their values should be interpreted with care.

\paragraph{Reference rows.}
Two rows of \cref{tab:cod}, shown in gray and in parentheses, are references, not competing baselines. IID was designed for intrinsic image decomposition, not illumination estimation. Its scores are valid, but they should be read together with its environment maps in \cref{fig:qualitative_additional_cod}. The DRM oracle selects among the per-object estimates using the ground truth illumination, which is unavailable at inference, so it bounds what any selection could achieve.

\vspace*{0pt}

\paragraph{Qualitative ablation study.}
The visual results of the simple average and zero consensus ablations on Under One Sun (\cref{fig:qualitative_additional_ablations}) further support the findings of the main paper. Both ablations produce blurrier illumination estimates, while removing consensus conditioning also leads to less accurate color and intensity estimates. The full CIR model better preserves fine illumination structures, highlighting the complementary roles of composition and consensus conditioning in recovering detailed and faithful illumination.

\section{Relighting Across All Probe Materials}
\label{sec:supp_rendering}

\vspace*{0pt}

\Cref{tab:probe_materials} reports the full rendering-based evaluation across the seven probe materials, ranging from diffuse to mirror-like reflectance as explained in the main paper. The main observation is that CIR's advantage over its ablations becomes increasingly pronounced as the probes become more specular. In terms of log-RMSE, the improvement over simple average grows from 0.02 for the diffuse probe to 0.14 for the mirror probe, while the improvement over the no-consensus variant increases from 0.01 to 0.12. This trend is also observed across the intermediate roughness levels, proving that composition and consensus conditioning are particularly beneficial when recovering high-frequency illumination details consistently with the reflectance. Compared with MultiGP, CIR achieves a slightly higher log-RMSE on the diffuse probe (0.55 vs. 0.50), but outperforms it on the mirror probe (2.02 vs. 2.21), while also improving PSNR (14.1 vs. 12.4) and LPIPS (0.45 vs. 0.50).

\section{Object Counts}
\label{sec:supp_controlled}

To test whether CIR truly benefits from complementary observations, we construct a controlled synthetic dataset in which adding objects progressively reveals new illumination directions, increasing spatial coverage. We render 30 scenes using Adobe3D geometries under held-out Laval Indoor and PolyHaven illuminations, with five objects rendered independently and added one at a time while keeping previously added objects unchanged. The first three objects cover on average $74\%$ of illumination directions, increasing to $87\%$ with five objects. To diversify the observed spatial supports, we also render each scene with all objects rotated by $15^\circ$ about the $x$-axis, keeping materials, camera, and illumination fixed. In this second configuration, coverage increases from $77\%$ to $89\%$. This yields 60 scene configurations in total, over which we average the results for each number of objects.

\begin{figure}[t]
    \centering

    \includegraphics[
        width=\columnwidth
    ]{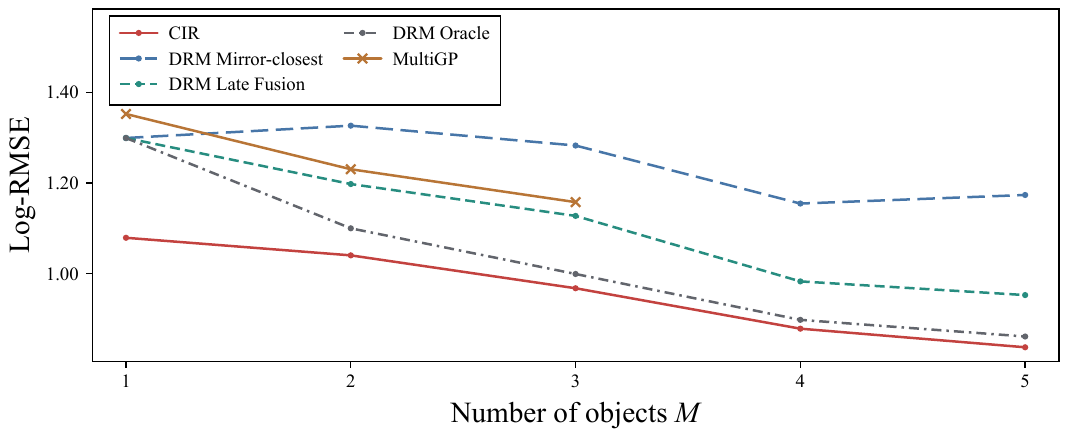}

    \vspace{4pt}

    \includegraphics[
        width=\columnwidth
    ]{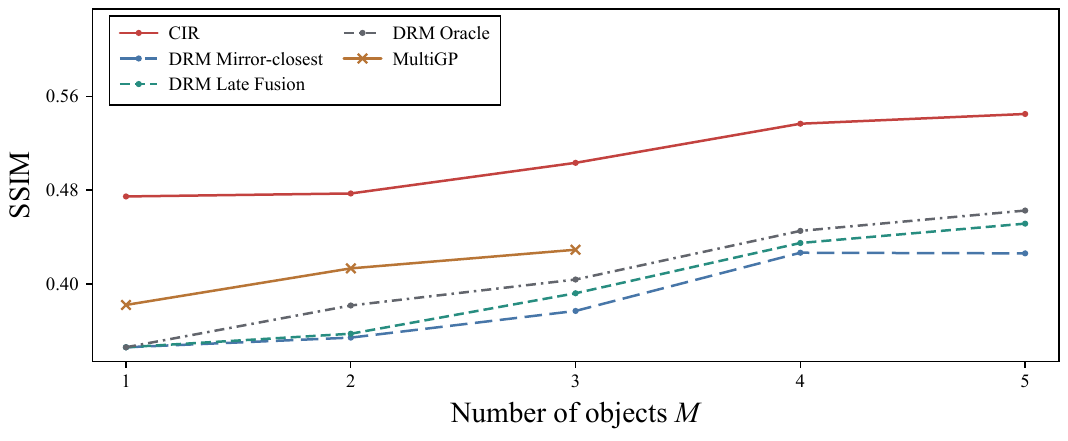}

    \caption{
    Controlled synthetic dataset evaluation as the number of
    objects increases from one to five.
    Top: log-RMSE ($\downarrow$).
    Bottom: SSIM ($\uparrow$).
    MultiGP improves with additional observations
    but is limited to three objects.
    CIR continues to benefit from additional objects
    beyond its training count of two.
    }

    \label{fig:controlled_object_count}
\end{figure}

\Cref{fig:controlled_object_count} shows the evolution of log-RMSE and SSIM as objects are progressively added. MultiGP improves with additional observations and outperforms DRM mirror-closest, but its architecture limits it to three objects. CIR achieves stronger improvements and continues to benefit from additional objects up to five, despite being trained with only two. The DRM variants (oracle and late fusion) also improve with additional observations, but remain behind CIR. These results demonstrate CIR's ability to compose complementary spatial evidence and generalize beyond the number of objects seen during training.

\section{Predicted Surface Normals}
\label{sec:supp_predicted_normals}

To assess the robustness of CIR to imperfect geometry but also to move toward a complete inverse rendering system applicable to real-world scenarios, we evaluate our final model on COD using surface normals predicted by StableNormal~\cite{stablenormal}, instead of ground-truth normals.

We estimate normals independently for each object. Given the HDR input image and its masks, we first crop each object using its bounding box with 64 pixels of padding. The HDR crop is then converted to a tone-mapped RGB image. The image is then resized to a maximum dimension of 1024 pixels and passed to StableNormal. The predicted normal field is converted to our camera-coordinate convention and normalized.

We then apply CIR, replacing ground-truth normals with these predictions while keeping everything else unchanged. Surface normals are used at two stages of our pipeline: to construct per-object reflectance maps and to estimate the spatial coverage used to compute the composition weights.

\begin{figure}[!htbp]
    \centering
    \begingroup
    \scriptsize

    \noindent
    \makebox[\columnwidth][l]{%
        \makebox[0.202\columnwidth][c]{Inputs}%
        \makebox[0.266\columnwidth][c]{CIR}%
        \makebox[0.266\columnwidth][c]{CIR + StableNormal~\cite{stablenormal}}%
        \makebox[0.266\columnwidth][c]{GT}%
    }
    \par\vspace{2pt}

    \noindent
    \includegraphics[width=\columnwidth]{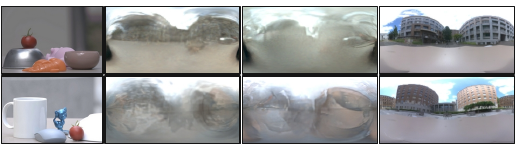}

    \endgroup

    \caption{
    Qualitative evaluation of CIR with predicted surface normals on two COD scenes. CIR + StableNormal recovers plausible illumination despite imperfect geometry, although a slight degradation compared to ground-truth normals is visible in the first row.
    }
    \label{fig:cod_stablenormal}
\end{figure}

Across the 79 images from COD, the predicted normals exhibit a mean angular error of approximately $18.4^\circ$ relative to ground truth, corresponding to a mean angular discrepancy of $34.9^\circ$ between the reflected directions in the environment map. As reported in \cref{tab:cod}, using predicted normals leads to a moderate degradation in performance, although the log-RMSE still decreases consistently as more objects are added, from 1.51 with one object to 1.15 with five. Nevertheless, the qualitative examples in \cref{fig:cod_stablenormal} show that CIR can still recover plausible illumination structures despite inaccuracies in the estimated geometry.

\begin{figure*}[t]
\centering

\begingroup
\scriptsize

\def\ablationinput#1{%
    \makebox[0.141\textwidth][c]{#1}%
}

\def\ablationheader#1{%
    \makebox[0.21475\textwidth][c]{#1}%
}

\noindent
\hbox to \textwidth{%
    \ablationinput{Inputs}%
    \ablationheader{\shortstack{CIR spatial only}}%
    \ablationheader{\shortstack{CIR frequency only}}%
    \ablationheader{\textbf{CIR}}%
    \ablationheader{GT}%
}

\par\vspace{2pt}

\noindent
\includegraphics[
    width=\textwidth
]{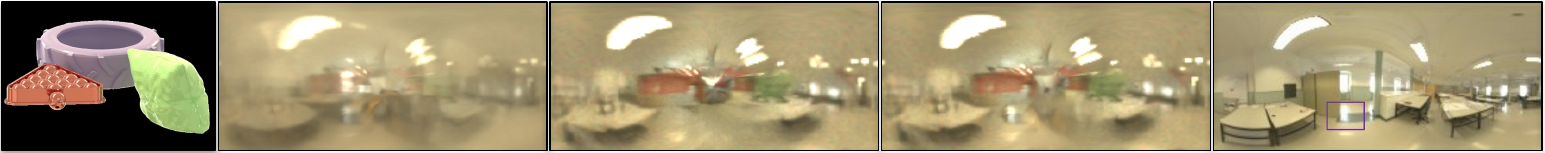}

\endgroup

\vspace{-3pt}

\caption{
The full CIR model better preserves illumination details
than either ablation.
Qualitative comparison on Under One Sun.
The frequency only variant fails to recover the light source
highlighted by the purple box in the middle of the environment map, while the spatial only variant
produces a blurrier illumination estimate.
In contrast, CIR recovers the highlighted source and preserves
sharper illumination structures.
}

\label{fig:weight_ablation_qualitative}
\end{figure*}

\section{Ablation of Spatial and Frequency Weights}

We evaluate the contribution of spatial and frequency weights on the Under One Sun dataset. We consider two ablations: spatial only, which sets all frequency weights to one, and frequency only, which assumes full spatial coverage for each object. Both retain the same composition. Table~\ref{tab:weight_ablation} compares these variants with the full CIR model. The frequency only ablation performs slightly worse than the full model, while the spatial only variant achieves slightly better metrics. However, similarly to the ablations presented in the main paper, the spatial only variant tends to produce blurrier illumination estimates, which can be favored by pixel-wise metrics despite the loss of fine details. \Cref{fig:weight_ablation_qualitative} illustrates these differences on a representative scene. The frequency only variant fails to recover the light source highlighted by the purple box in the ground-truth, while the spatial only variant produces a blurrier illumination estimate. In contrast, the full CIR model successfully recovers the highlighted light source while preserving sharper illumination details than the spatial only ablation.

\label{sec:supp_halves}
\begin{table}[t]
\centering
\scriptsize
\setlength{\tabcolsep}{3pt}

\resizebox{\columnwidth}{!}{%
\begin{tabular}{lcccc}
Method & log-RMSE $\downarrow$ & PSNR $\uparrow$ & SSIM $\uparrow$ & LPIPS $\downarrow$ \\
\midrule

CIR spatial only & \textbf{1.10} & \textbf{15.0} & \textbf{0.48} & \underline{0.55} \\

CIR frequency only & 1.17 & 14.7 & \underline{0.47} & \textbf{0.54} \\

\rowcolor{cirblue}
\textbf{CIR} & \underline{1.16} & \underline{14.8} & \underline{0.47} & \textbf{0.54} \\

\end{tabular}%
}

\caption{
Ablation of spatial and frequency weights on Under One Sun.
Removing frequency weighting slightly improves pixel-wise metrics but produces blurrier illumination estimates.
In contrast, removing spatial coverage slightly degrades quantitative performance, supporting its contribution to accurate illumination recovery.
The full CIR model combines both components to better preserve illumination details.
}
\label{tab:weight_ablation}
\end{table}

\section{Accuracy and Diversity Analysis}
\label{sec:supp_accuracy_diversity}

\begin{table}[!t]
\centering
\tiny
\setlength{\tabcolsep}{5pt}

\begin{adjustbox}{width=0.96\columnwidth}
\begin{tabular}{llccc}
Evaluation & Method & ES $\downarrow$ & Acc. $\downarrow$ & Div. \\
\midrule

Frequency & MultiGP~\cite{yoshii2026underonesun}
          & 0.149 & 0.221 & \textbf{0.072} \\

\rowcolor{cirblue}
          & \textbf{CIR}
          & \textbf{0.148} & \textbf{0.174} & 0.026 \\

\midrule

Spatial   & MultiGP~\cite{yoshii2026underonesun}
          & 0.395 & 0.621 & \textbf{0.226} \\

\rowcolor{cirblue}
          & \textbf{CIR}
          & \textbf{0.391} & \textbf{0.568} & 0.177 \\

\end{tabular}
\end{adjustbox}

\caption{
Decomposition of the energy score (ES) into accuracy (Acc.) and diversity (Div.) components.
CIR achieves better accuracy than MultiGP in both frequency and spatial evaluations, but exhibits lower diversity.
}
\label{tab:energy_score_decomposition}
\end{table}

To further analyze the quality of the predicted illumination distributions, we decompose the energy score into an accuracy term, measuring the distance between predictions and ground truth, and a diversity term, measuring the dispersion among predictions:
\begin{equation}
\mathrm{ES}
=
\underbrace{\mathbb{E}\|X-y\|_2}_{\text{Accuracy}}
-
\underbrace{\frac{1}{2}\mathbb{E}\|X-X'\|_2}_{\text{Diversity}},
\end{equation}
where $X$ and $X'$ are independent samples from the predicted illumination distribution, and $y$ denotes the ground-truth illumination.

\Cref{tab:energy_score_decomposition} reports the energy score and its two components for CIR and MultiGP in both frequency and spatial evaluations. CIR achieves a lower energy score in both settings as seen in the main paper. But more importantly, CIR consistently achieves a lower accuracy term than MultiGP, indicating that its predicted illuminations are, on average, closer to the ground truth. However, CIR also exhibits lower diversity, showing that its predictions are more concentrated. This reduced diversity partly offsets CIR's accuracy advantage in the energy score, explaining why both methods achieve relatively similar overall scores. These results highlight an accuracy-diversity trade-off: CIR produces more accurate but less diverse illumination estimates, whereas MultiGP generates a broader range of predictions at the cost of higher estimation error.

\end{document}